\PassOptionsToPackage{table}{xcolor}
\documentclass[letterpaper]{article} 
\usepackage{aaai2027}  
\usepackage[hyphens]{url}  
\usepackage{graphicx} 
\usepackage{natbib}  
\usepackage{caption} 
\usepackage{algorithm}
\usepackage{algorithmic}

\usepackage{newfloat}
\usepackage{listings}
\DeclareCaptionStyle{ruled}{labelfont=normalfont,labelsep=colon,strut=off} 
\floatstyle{ruled}
\newfloat{listing}{tb}{lst}{}
\floatname{listing}{Listing}

\usepackage{booktabs}

\usepackage{amsmath}
\usepackage{amssymb}
\usepackage{cleveref}
\usepackage{multirow}
\newcommand{\best}[1]{\cellcolor{gray!20}\textbf{#1}}
\usepackage[caption=false]{subfig}
\usepackage{titletoc}
\usepackage{wrapfig}

\title{CatalytOne: A Graph–Language Multimodal Model for Catalytic Materials}
\author{
    Yanjie Li \textsuperscript{\rm 1,\rm 2,\rm 4},
    Jian Xu\textsuperscript{\rm 2,\rm 3},
    Shiming Xiang \textsuperscript{\rm 2,\rm 3,\rm 5},
    Weijun Li\textsuperscript{\rm 1,\rm 2,\rm 4}\corresponding,
    Cheng-lin Liu\textsuperscript{\rm 2,\rm 3,\rm 5}\corresponding,
}
\affiliations{

    \textsuperscript{\rm 1}AnnLab, Institute of Semiconductors, Chinese Academy of Sciences, Beijing, China\\
    \textsuperscript{\rm 2}Zhongguancun Academy, Beijing,China\\
    \textsuperscript{\rm 3}State Key Laboratory of Multimodal Artificial Intelligence Systems, Institute of Automation, Chinese Academy of Sciences Beijing,China\\
    \textsuperscript{\rm 4}School of Electronic, Electrical and Communication Engineering, University of Chinese Academy of Sciences, Beijing, China\\
    \textsuperscript{\rm 5} School of Artificial Intelligence, University of Chinese Academy of Sciences, Beijing, China\\
    
    Emails: wjli@semi.ac.cn; liucl@nlpr.ia.ac.cn
}

\begin{document}

\maketitle

\begin{abstract}
Property prediction and inverse design are two core tasks in data-driven materials discovery, yet existing methods typically model them separately. In mainstream closed-loop inverse design systems, structure generation and property evaluation are often performed by two independent models. Differences in their representation spaces and data distributions may lead to mismatched domains of applicability, introducing distribution shifts and evaluation biases that reduce the reliability and stability of the generation–evaluation process. In this work, we propose CatalytOne, a graph–text multimodal large language model that unifies catalytic material property prediction and CIF-level inverse generation within a shared representation space. CatalytOne adopts a two-stage training strategy. {In the first stage, multimodal supervised fine-tuning jointly learns property prediction and inverse design, capturing the bidirectional relationship between catalytic configurations and target properties within a shared representation space.} In the second stage, Group Relative Policy Optimization (GRPO) is introduced together with a multi-objective reward function that accounts for factors such as the physical plausibility of generated CIFs, thereby improving structural quality. Experimental results demonstrate that CatalytOne achieves strong performance on both property prediction and inverse design tasks. 
\end{abstract}

\begin{links}
    \link{Code}{https://github.com/1716757342/CatalytOne}
\end{links}

\section{Introduction}
\label{Introduction}

Property prediction and inverse design are two core tasks in data-driven materials discovery. The former predicts target properties from material structures, whereas the latter generates candidate structures from specified property requirements. Existing materials inverse-design systems commonly adopt a closed-loop framework in which the generative model and the property-evaluation model are developed independently. Specifically, a generative model first proposes candidate structures conditioned on target properties, after which a separately trained property predictor or physics-based simulator ranks and screens the candidates. Although this modular paradigm offers considerable implementation flexibility, it also introduces a fundamental inconsistency into the closed loop. The generator and evaluator may employ different material representations, be trained on different data distributions, and possess distinct domains of applicability. Consequently, structures considered reasonable by the generator may fall outside the reliable prediction domain of the evaluator. Conversely, the evaluator may produce overconfident predictions for generated structures that deviate substantially from its training distribution. Such mismatches in representation spaces and data distributions can introduce distribution shifts and evaluation biases, which may accumulate over multiple iterations and ultimately reduce the stability and reliability of the inverse-design process. Fundamentally, property prediction and inverse design represent two directions of the same structure–property relationship: given a catalytic configuration, the model should predict its target property; given a target property and chemical constraints, the model should generate a corresponding structure. {By jointly learning these two directions within a unified model, structural and property information can interact in a shared representation space, potentially alleviating the representation and distribution mismatches between independent generators and evaluators.}

Motivated by this perspective, we propose CatalytOne, a graph–text multimodal large language model that unifies catalytic material property prediction and CIF-level inverse generation. CatalytOne integrates an Euclidean group in 3 dimensions-equivariant (E(3)-equivariant) geometric encoder with a large language model and uses cross-modal projection to jointly model three-dimensional atomic structures, structured text, continuous properties, and CIF sequences within a shared representation space. In this framework, energy prediction and target-conditioned structure generation are performed by the same model, resulting in a more consistent generation–evaluation mechanism. CatalytOne adopts a two-stage training strategy. In the first stage, multimodal supervised fine-tuning jointly learns property prediction and inverse generation, enabling the model to capture the bidirectional relationship between catalytic structures and target properties while allowing the two tasks to reinforce each other. In the second stage, Group Relative Policy Optimization (GRPO)\cite{shao2024deepseekmath} is introduced together with a multi-objective reward function that considers CIF parseability, structural validity, compositional consistency, and physical plausibility. This reinforcement-learning stage further improves the integrity and usability of the generated structures.

Experiments on OC20 and OC20-Dense \cite{chanussot2021oc20}(Please refer to Appendix Multimodal Dataset Construction for Energy Prediction and Inverse Design for details of the dataset.) demonstrate that CatalytOne achieves strong performance in both adsorption adsorption prediction and inverse-design tasks. Compared with conventional decoupled frameworks, the unified model achieves higher target-structure generation success rates and better performance in terms of CIF parseability, compositional consistency, and physical constraints. These results indicate that jointly modeling property prediction and structure generation within a shared representation space can effectively improve the consistency, reliability, and stability of closed-loop inverse design for catalytic materials. 
Our contributions are as follows

\begin{itemize}
  \item \textbf{A unified model and dataset for property prediction and inverse design.} We propose CatalytOne, which unifies catalytic-material energy prediction and CIF-level inverse generation within a single graph–text multimodal large language model. {By enabling the “structure-to-property” and “property-to-structure” mappings to share model parameters and representation spaces, CatalytOne provides a unified framework for potential knowledge transfer between the two tasks.} In addition, we introduce the first multimodal dataset in this field that jointly contains property-prediction samples and inverse-design samples.

  \item \textbf{Multimodal closed-loop iterative optimization.} Unlike existing methods that feed selected high-quality CIFs back to the generative model solely in textual form, CatalytOne directly encodes the geometric information of high-quality structures using EquiformerV2 and leverages the resulting structural representations to guide subsequent generation. This mechanism mitigates the loss of spatial information caused by CIF textualization, thereby improving the effectiveness of iterative candidate refinement.

  \item \textbf{Generation-assisted property prediction under missing-structure settings.} When only partial textual information is available or explicit three-dimensional structures are missing, CatalytOne first generates plausible candidate CIFs to reconstruct the underlying geometric configurations and then performs multimodal property prediction. This strategy alleviates configurational ambiguity in textual representations, particularly for distinct configurations within the same material system, and improves property prediction under missing-structure settings.
  
  \item \textbf{A multi-objective reward mechanism for CIF quality.} We design a multi-objective reward function for GRPO that evaluates generated structures in terms of CIF parseability, structural validity, compositional consistency, and physical plausibility. This reward mechanism reduces syntax errors, composition mismatches, and physically unreasonable atomic arrangements, thereby improving the overall quality and usability of generated CIFs.

\end{itemize}

\begin{figure*}[htp]
\centering
\vspace{-0.5cm}
\hspace{-8pt}
\includegraphics[width=178mm]{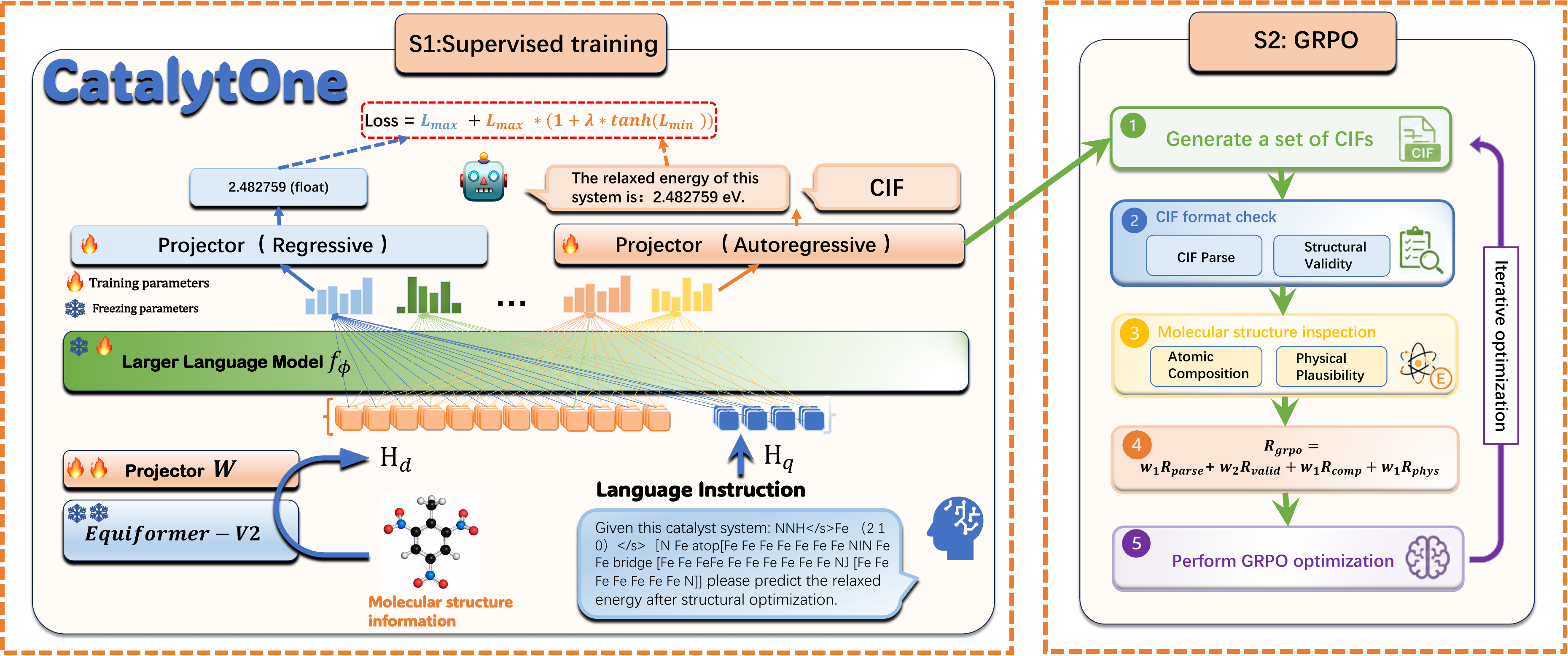}
\caption{
Schematic illustration of the CatalytOne framework. EquiformerV2 extracts geometric embeddings from 3D atomistic structures under periodic boundary conditions, while the structured text is encoded using a CatBERTa-style three-part string template. The two streams are first aligned in the latent space via contrastive learning, then fused within a multimodal LLM backbone, and finally jointly accomplish adsorption-energy prediction and structure generation through a numerical regression head and an autoregressive head. In order to make the quality of the generated CIF file higher, we design the reward function in the second stage and strengthen and fine-tune the model through GRPO.
}
\label{fig-1}
\end{figure*}
\section{Related Work}

\subsection{Equivariant Graph Neural Networks for Energy Prediction}

Equivariant graph neural networks have become a standard approach for modeling three-dimensional atomistic systems. Early methods such as SchNet~\cite{schutt2018schnet} and DimeNet/DimeNet++~\cite{klicpera2020dimenet,klicpera2020dimenetpp} introduced continuous-filter convolutions and directional message passing, respectively. GemNet and GemNet-OC~\cite{gasteiger2021gemnet,gasteiger2022gemnetoc} further incorporated higher-order geometric interactions and achieved strong performance on OC20.

Subsequent models, including SE(3)-Transformer, EGNN, PaiNN, NequIP, MACE, and Allegro~\cite{fuchs2020se3transformer,satorras2021egnn,schutt2021painn,batzner2022nequip,batatia2022mace,musaelian2023allegro}, improved rotational equivariance and geometric expressiveness. Equiformer and EquiformerV2~\cite{liao2023equiformer,liao2024equiformerv2} combine irreducible representations with Transformer attention and achieve state-of-the-art performance on OC20/OC22. Although these models accurately capture local three-dimensional geometry, they are not designed to directly incorporate textual descriptions or experimental context.{ ~\cite{hu2025improving}improved multi-task GNNs for molecular property prediction by imputing missing labels to alleviate label sparsity.}

\subsection{Language-Based Materials Property Prediction}

Text- and composition-based models provide an alternative when explicit three-dimensional structures are unavailable. Roost and CrabNet~\cite{goodall2020roost,wang2021crabnet} predict properties from chemical compositions, while MOFormer and TransPolymer~\cite{moformer2023,transpolymer2023} represent materials using structured sequences. Domain-specific models such as MatSciBERT and MatBERT~\cite{gupta2022matscibert,matbert2021} further exploit scientific literature for materials-related tasks.

For adsorption-energy prediction, CatBERTa~\cite{ock2023catalyst} maps structured catalyst descriptions to energy values, but cannot reliably distinguish different configurations represented by identical text. GAP-CatBERTa~\cite{ock2024gapcatberta} partially addresses this limitation through graph-assisted contrastive pretraining, although inference remains text-only. MatterChat~\cite{tang2026multimodal} aligns structural encoders with large language models for multimodal property prediction and question answering, but does not support structure-level inverse design. In contrast, CatalytOne jointly processes text and three-dimensional structures and supports both property prediction and conditional generation.

\subsection{Structure Generation and Inverse Design}

Materials inverse design has traditionally relied on graph-based or equivariant generative models, including G-SchNet, CDVAE, DiffCSP, MatterGen, and MatterSim~\cite{g-schnet,cdvae,diffcsp,mattergen,mattersim}. These methods learn structural distributions and support conditional or property-guided generation. Language-model-based methods instead treat crystallographic structures as sequences. CrystaLLM~\cite{antunes2024crystallm}, for example, generates CIF files autoregressively under target conditions, demonstrating the feasibility of the ``structure-as-text'' paradigm.

Most existing approaches separate structure generation from property evaluation, requiring an external predictor or simulator to rank generated candidates. This decoupled design may introduce representation and distribution mismatches between the generator and evaluator. Recent methods such as UniMate and UniGenX~\cite{zhan2025unimate,zhang2025unigenx} have explored more unified formulations by combining generation with property-related constraints. CatalytOne advances this direction by jointly learning adsorption-energy prediction and CIF generation within a shared graph--text representation space, followed by reinforcement optimization for structural integrity and physical plausibility.

\section{Method}

\subsection{Overall framework}
In this work, we propose CatalytOne,  a multimodal large language model for catalytic materials property prediction. During inference,  CatalytOne takes both the 3D molecular structure and its corresponding textual description as inputs(For details on the data format and structure-to-string conversion, please refer to Appendix~\ref{app:data_format}.),  thereby explicitly combining the geometric and semantic modalities to perform property prediction, while still functioning properly when only the text modality or 3D molecular structure is available. Specifically, as shown in \cref{fig-1}, CatalytOne employs EquiformerV2~\cite{liao2024equiformerv2} as a 3D molecular feature extractor to encode atomistic structures under periodic boundary conditions; meanwhile, the structured textual representation of the catalytic system is provided to the multimodal LLM as part of the prompt. The geometric embedding is aligned with the text embedding via a linear projection, and the two are then fused through cross-modal interactions within a unified Transformer backbone. On the output side, we adopt a dual-head design\cite{dual1, dual2}: a numerical regression head that directly regresses relaxed adsorption energy, and an autoregressive head that generates energy-related text or structure tokens. The joint training loss function is, 
\begin{equation}
    \mathcal{L}_{\mathrm{MMTG}}
    = L_{\max}\,\Bigl(2 + \lambda\,\tanh(L_{\min})\Bigr),
\end{equation}
Where,$
    L_{\max},L_{\min} = \max\!,\min\!\bigl(L_{\mathrm{MAE}},\,L_{\mathrm{CE}}\bigr)
$, Additional details can be found in Appendix~\ref{appendix:mmtg_vs_others}. 

Training follows a four-phase pipeline, including three phases in S1 and one phase in S2. In Phase~1, we freeze the LLM parameters and train only EquiformerV2 and the projection layer, aligning geometric and textual embeddings via cross-modal contrastive learning to endow the model with preliminary predictive capability. In Phase~2, we unfreeze all parameters and conduct joint pretraining on a larger-scale multimodal dataset to further strengthen complementary modeling between graph and text. In Phase~3, we freeze EquiformerV2 and the projection layer and perform instruction fine-tuning only on the LLM, enabling CatalytOne to execute property-prediction and inverse-design instructions in natural language. 
In Phase~4, in order to make the quality of CIF files generated by the model higher, we designed a reward function to constrain the generated CIF from four aspects of parse, validity, atomic composition and physical rationality. And GRPO is used to strengthen and fine-tune the model.
Furthermore, please refer to Appendix (Training pipeline for Step-1) for details of the supervised training conducted in the first stage.
With this design, the model can fully exploit geometric details when 3D coordinates are available, and degrades to a strong text-only predictor when the graph is missing. 
Moreover, as shown in \cref{fig-2}, even when only textual information is available—and even when that information is incomplete—the model can still generate candidate CIF structures from the available text. The generated CIFs can serve two purposes: first, they can supplement missing textual information about the catalytic system; second, they can be used as inputs to Equiformer-V2, thereby enabling more accurate property prediction. More importantly, the model can further perform inverse design conditioned on target energy requirements.

\subsection{Structural Integrity Optimization Based on GRPO}
\label{sec:grpo}

After supervised fine-tuning, the model acquires a basic capability to generate CIF structures. However, the generated results may still contain syntax errors, inconsistent elemental compositions, missing structural fields, or physically unreasonable atomic arrangements. To improve the engineering usability and physical plausibility of the generated structures, GRPO is employed in the second stage to perform reinforcement fine-tuning of the generation policy.

Let the conditional input be denoted by $x$, the current generation policy by $\pi_\theta(y\mid x)$, and the supervised fine-tuning model obtained in the first stage by the frozen reference policy $\pi_{\mathrm{ref}}(y\mid x)$. For each input $x$, $K$ candidate CIFs are sampled online from the current policy:
\begin{equation}
    \{y^{(1)},y^{(2)},\ldots,y^{(K)}\}
    \sim \pi_\theta(\cdot\mid x).
\end{equation}

\subsubsection{Structural Quality Reward}

To evaluate the quality of generated CIFs from multiple perspectives, a composite reward is constructed based on compositional consistency, parseability, structural validity, and physical plausibility:
\begin{equation}
\begin{aligned}
R(x,y)={}&
\omega_{\mathrm{comp}}R_{\mathrm{comp}}(x,y)
+\omega_{\mathrm{parse}}R_{\mathrm{parse}}(y)\\
&+\omega_{\mathrm{valid}}R_{\mathrm{valid}}(y)
+\omega_{\mathrm{phys}}R_{\mathrm{phys}}(y).
\end{aligned}
\label{eq:pvcp}
\end{equation}

Here, $R_{\mathrm{comp}}$ measures whether the element types and atom counts in the generated structure are consistent with the target composition; $R_{\mathrm{parse}}$ determines whether the generated text can be successfully processed by a standard CIF parser; $R_{\mathrm{valid}}$ checks the validity of structural information, including the unit cell, coordinates, atom count, and density; and $R_{\mathrm{phys}}$ penalizes atomic overlaps as well as abnormally sparse or overcrowded structures.

The reward weights used in the experiments are
\begin{equation}
    \left(
    \omega_{\mathrm{comp}},
    \omega_{\mathrm{parse}},
    \omega_{\mathrm{valid}},
    \omega_{\mathrm{phys}}
    \right)
    =(0.60,0.20,0.10,0.10).
\end{equation}
The detailed piecewise definitions and geometric thresholds of the individual reward terms are provided in the appendix \ref{grpo_loss}.

\subsubsection{Group Relative Policy Optimization}

Let the reward of the $k$-th candidate structure be
\begin{equation}
    r_k=R\!\left(x,y^{(k)}\right).
\end{equation}
GRPO constructs the advantage function using relative rewards within the candidate group generated for the same input. The mean and standard deviation of the group rewards are respectively defined as
\begin{equation}
    \mu=\frac{1}{K}\sum_{k=1}^{K}r_k,
    \qquad
    \sigma=
    \sqrt{
        \frac{1}{K}\sum_{k=1}^{K}(r_k-\mu)^2+\epsilon
    },
\end{equation}
from which the group-relative advantage of candidate $y^{(k)}$ is obtained as
\begin{equation}
    A_k=\frac{r_k-\mu}{\sigma}.
\label{eq:group_advantage}
\end{equation}

Group-wise normalization makes policy updates depend on the relative quality of each candidate within the current group rather than on the absolute reward scale. When $A_k>0$, the model increases the generation probability of the corresponding candidate; when $A_k<0$, the candidate and similar outputs are suppressed.

To prevent the reinforcement-learning policy from deviating excessively from the supervised fine-tuning model, a KL regularization term with respect to the reference policy is further introduced. The GRPO objective is written as
\begin{equation}
\mathcal{L}_{\mathrm{GRPO}}
=
-\frac{1}{K}
\sum_{k=1}^{K}
\left[
    A_k
    \log\pi_\theta\!\left(y^{(k)}\mid x\right)
    -
    \beta
    D_{\mathrm{KL}}
    \left(
        \pi_\theta\Vert\pi_{\mathrm{ref}}
    \right)
\right],
\label{eq:grpo_loss}
\end{equation}
where $\beta$ is the KL regularization coefficient. This objective increases the generation probabilities of high-reward CIFs within each group while constraining policy drift through the reference policy.

The second stage primarily optimizes the formatting integrity, compositional correctness, and physical feasibility of the generated structures. It does not directly optimize target-property matching, but instead provides reliable candidate structures for subsequent target-oriented closed-loop optimization.


\begin{table*}[t]
  \centering
  \vspace{-0.7cm}
  \caption{Performance comparison between CatalytOne and text-based baseline models on OC20 and OC20-Dense. CatalytOne* denotes a model trained multimodally but using only text inputs during inference. CatalytOne$^\Delta$indicates that the 3D molecular structure is input at inference time, but prompt does not have a textual description of the catalytic system}
  \label{tab-1}
  \resizebox{\linewidth}{!}{%
  \begin{tabular}{l l l cc cc}
    \toprule
    & \multicolumn{1}{c}{Pretrain Data}
    & \multicolumn{1}{c}{Fine-tuning Data}
    & \multicolumn{2}{c}{Prediction Results}
    & \multicolumn{2}{c}{Improvement from CatBERTa} \\
    \cmidrule(lr){4-5} \cmidrule(lr){6-7}
    &  &  & MAE [eV] (\(\downarrow\)) & \(R^2\) [-] (\(\uparrow\))
       & MAE (\%) (\(\downarrow\)) & \(R^2\) (\%) (\(\uparrow\)) \\
    \midrule
    \multirow{1}{*}{CatBERTa}
      & --           & OC20-Dense (16k)     & \(0.542 \pm 0.011\) & \(0.712 \pm 0.008\) & --     & --    \\
    \midrule
    \multirow{1}{*}{GAP-CatBERTa}
      & OC20 (340k)  & OC20-Dense (16k)     & \(0.502 \pm 0.010\) & \(0.764 \pm 0.008\) & \(-7.38\) & \(+7.30\)  \\
    \midrule
      \multirow{1}{*}{MatterChat}
      & OC20 (340k)  & OC20-Dense (16k)     & \(0.448 \pm 0.012\) & \(0.806 \pm 0.011\) & \(-17.3\) & \(+13.2\)  \\
    \midrule
      \multirow{1}{*}{{CatalytOne$^\Delta$}}
  
    & {OC20 (340k)}  & {OC20-Dense (16k)} 
    & {\(0.441 \pm 0.014\)} & {\(0.801 \pm 0.016\)} & {\(-18.6\)} & {\(+12.5\)}  \\
    \midrule
    \multirow{1}{*}{CatalytOne*}
      & OC20 (340k)  & OC20-Dense (16k)     & \(0.482 \pm 0.011\) & \(0.792 \pm 0.010\) & \(-12.0\) & \(+11.2\)  \\
    \midrule
    \multirow{1}{*}{CatalytOne}
      & OC20 (340k)  & OC20-Dense (16k)
      & \best{$0.427 \pm 0.014$} & \best{$0.818 \pm 0.012$}
      & \best{$-21.2$} & \best{$+14.9$}  \\
    \bottomrule
  \end{tabular}%
  }
\end{table*}
\subsection{Auxiliary Property Prediction and Inverse Design}
\begin{figure}[t]
\centering
\includegraphics[width=0.95\columnwidth]{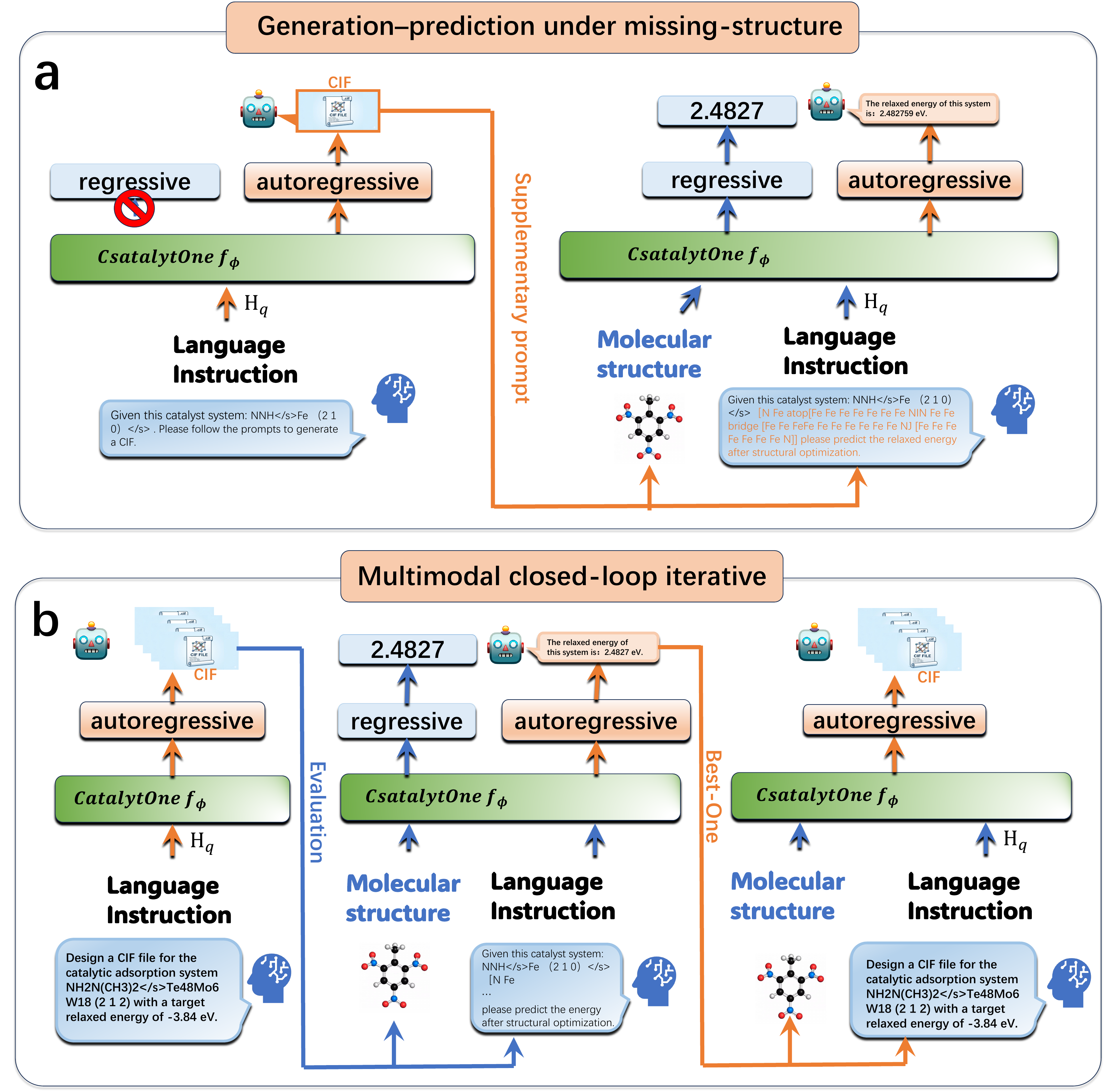}
\vspace{-2mm}
\caption{Workflow of auxiliary property prediction and inverse design.}
\label{fig-2}
\vspace{-2mm}
\end{figure}
The CIF-generation task is formulated as a text-only question-answering task and primarily covers two scenarios.

First, for auxiliary property prediction, when part of the textual information is unavailable but the adsorption energystill needs to be predicted, we provide only the first two segments, or only the first segment, of the three-part textual representation. The large language model then autoregressively generates the corresponding CIF file, as shown in Fig.~\ref{fig-2}a. Atomic coordinates and elemental information are subsequently extracted from the generated CIF and used for multimodal property prediction.

Second, for inverse design, as shown in Fig.~\ref{fig-2}b, the chemical composition and target energy are provided as input, and the model generates CIF structures expected to satisfy the target energy. The generated CIFs are then fed back into the same model for property prediction, and the best-performing CIF in the current iteration is selected. This CIF is subsequently encoded by Equiformer-V2 and used as contextual structural information, based on which the model iteratively generates a new round of candidate CIFs.
\begin{table}
  \centering
  \caption{Performance comparison between CatalytOne and classical GNN baselines on OC20 (340k).}
  \label{tab-2}
  \resizebox{\linewidth}{!}{%
  \begin{tabular}{l c cc}
    \toprule
    & \multicolumn{1}{c}{Training Data}
    & \multicolumn{2}{c}{Prediction Results} \\
    \cmidrule(lr){3-4}
    &  & MAE [eV] (\(\downarrow\)) & \(R^2\) [-] (\(\uparrow\)) \\
    \midrule
    GemNet-OC    & OC20+OC20-Dense         & \(0.822 \pm 0.016\) & \(0.436 \pm 0.017\) \\
    SchNet       & OC20+OC20-Dense          & \(0.962 \pm 0.013\) & \(0.338 \pm 0.013\) \\
    PaiNN        & OC20+OC20-Dense          & \(0.896 \pm 0.018\) & \(0.352 \pm 0.018\) \\
    DimeNet++    & OC20+OC20-Dense          & \(0.701 \pm 0.013\) & \(0.597 \pm 0.016\) \\
    Equiformer   & OC20+OC20-Dense          & \(0.797 \pm 0.011\) & \(0.453 \pm 0.017\) \\
    EquiformerV2 & OC20+OC20-Dense          & \(0.658 \pm 0.006\) & \(0.664 \pm 0.015\) \\
    UMA          &OC20+OC20-Dense & $0.624 \pm 0.015$ & $0.702 \pm 0.015$ \\
    E2GNN        & OC20+OC20-Dense & $0.668 \pm 0.012$ & $0.651 \pm 0.014$ \\
    {MACE }       & OC20+OC20-Dense & $0.664 \pm 0.014$ & $0.652 \pm 0.016$ \\
    {UniMate}      & OC20+OC20-Dense & $0.481 \pm 0.012$ & $0.793 \pm 0.014$ \\
    {UniGenX}      & OC20+OC20-Dense & $0.490 \pm 0.014$ & $0.784 \pm 0.016$ \\
    CatalytOne*     & OC20+OC20-Dense          & \(0.584 \pm 0.016\) & \(0.724 \pm 0.017\) \\
    CatalytOne      & OC20+OC20-Dense
                 & \best{$0.427 \pm 0.014$} & \best{$0.818 \pm 0.012$} \\
    \bottomrule
  \end{tabular}%
  }
\end{table}
\section{Results}
In this paper, we evaluate CatalytOne from multiple perspectives. In Section~5.1, we compare CatalytOne with recent language-model-based baselines. In Section~5.2, we evaluate CatalytOne against traditional graph-based baselines. In Section~5.3, we visualize the feature-alignment status in the latent space and the model's discriminability for samples from the same system with different configurations. In Section~5.4, we test whether prediction accuracy can be improved in scenarios where crystal-structure information is missing by first generating a CIF with the model and then complementing the input information.
\begin{figure*}[htp]
    \centering
    \vspace{-1.3cm}
    \setlength{\belowcaptionskip}{0cm}
    \subfloat[]{
        \includegraphics[width=0.64\linewidth]{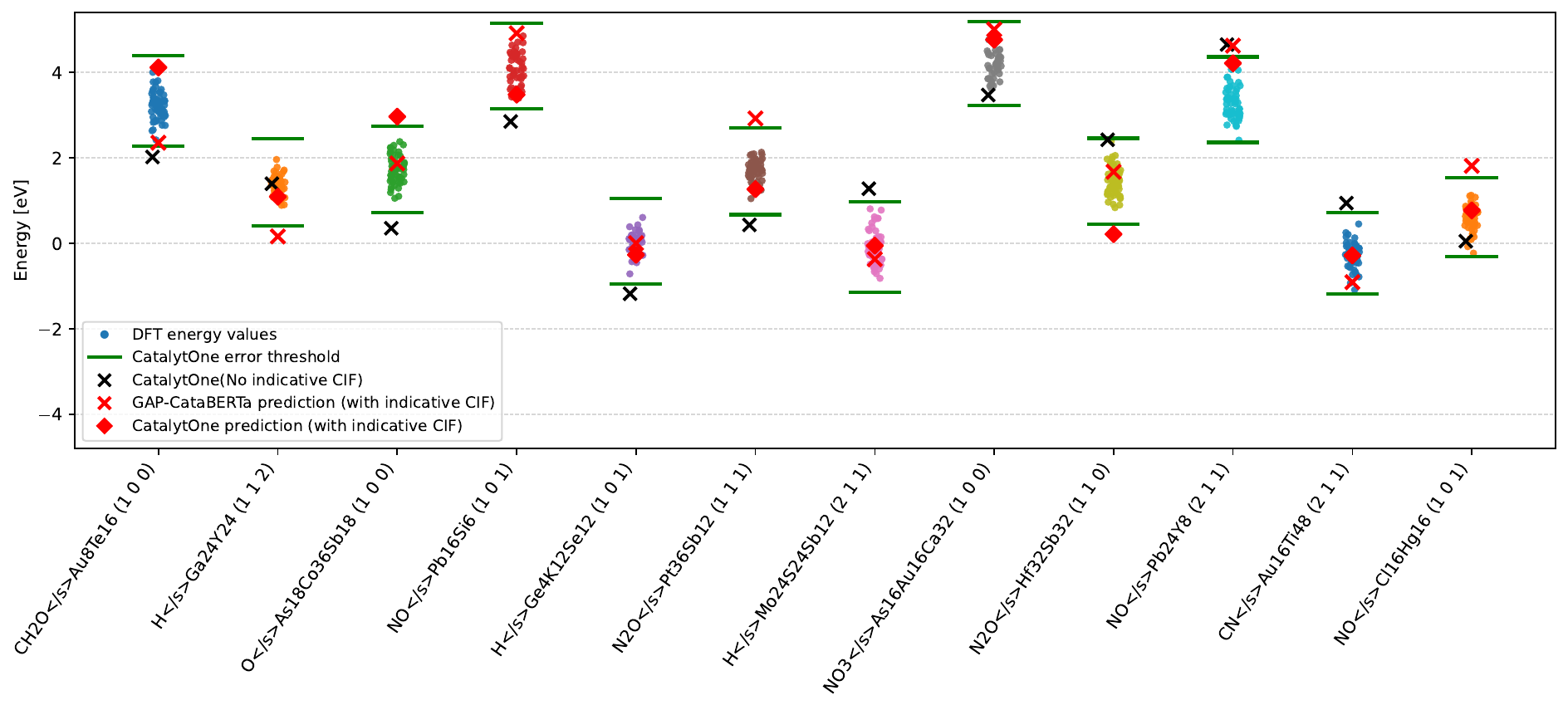}
        \label{PIRa}
    }
    \subfloat[]{
        \includegraphics[width=0.33\linewidth]{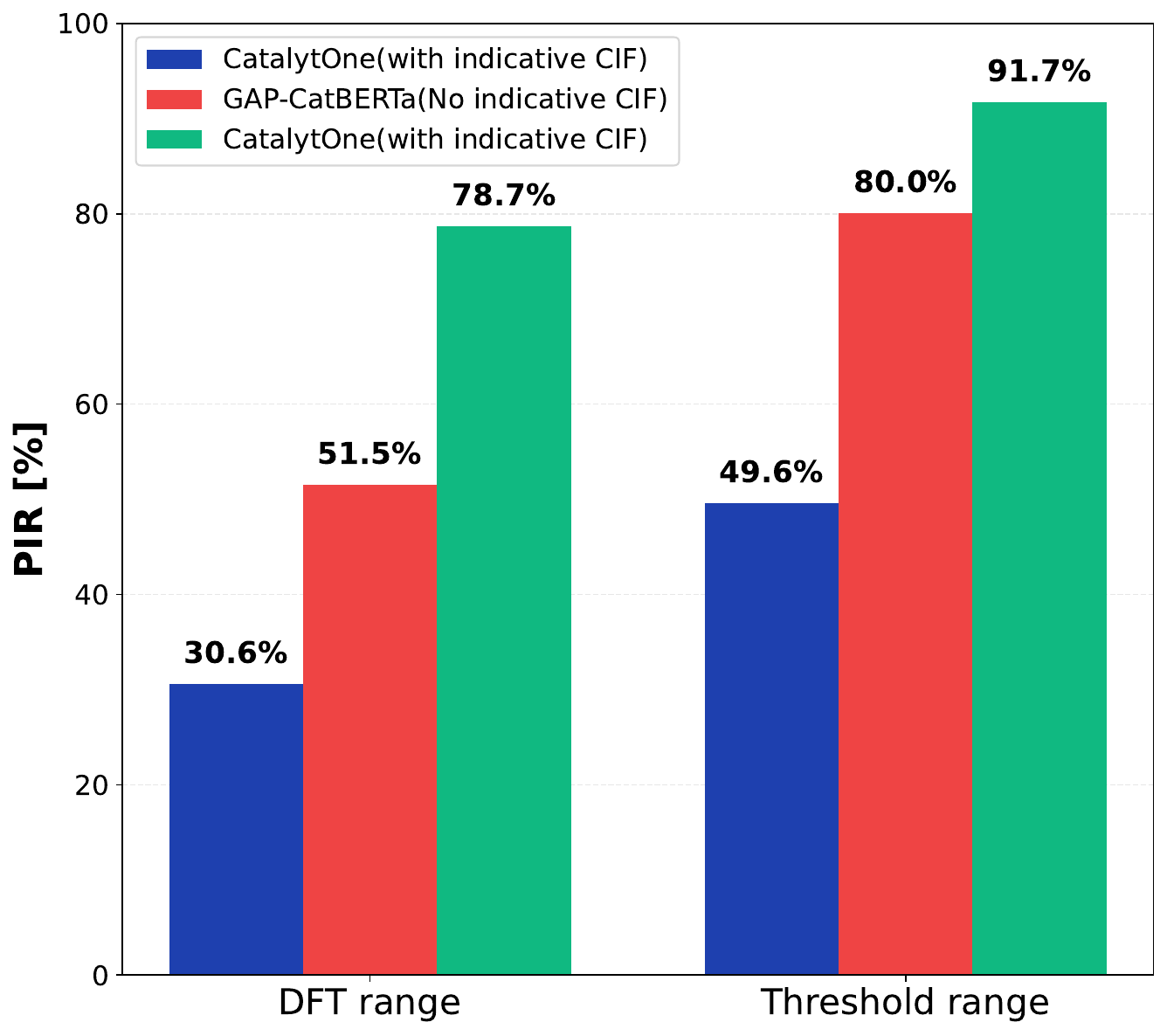}
        \label{PIRb}
    }
     \caption{
    Performance changes of CatalytOne when using LLM-generated indicative CIFs as inputs under missing-structure settings.
    (a) Twelve representative examples selected from 66 adsorbate--catalyst pairs, where colored dots denote the energies of different adsorption configurations for each pair.
    (b) Prediction Inclusion Ratio (PIR) over the 66 pairs, which measures the improvement in prediction accuracy after adding indicative CIF to the input.}
    \label{fig3}
\end{figure*}

\subsection{Comparison with Energy Prediction Baselines}

We compare CatalytOne with two categories of adsorption-energy 
prediction baselines: (1) language-model-based methods, including 
CatBERTa and GAP-CatBERTa, with the latter incorporating 
Graph-Assisted Pretraining (GAP); and (2) atomistic graph neural 
networks, including SchNet, PaiNN, DimeNet++, GemNet-OC, and 
Equiformer. For fair comparison, all methods are trained on the 
same 340k-sample OC20+OC20-Dense training set and evaluated on 
a consistent test split. Language-model-based methods are 
additionally evaluated on OC20-Dense. Experimental details are 
provided in Appendix~\ref{Data_OC20}, with results summarized 
in \cref{tab-1,tab-2}.

As shown in \cref{tab-1}, GAP-CatBERTa outperforms CatBERTa, 
highlighting the benefits of incorporating 3D geometric information 
into text-based pretraining. Under identical training-data settings, 
CatalytOne* (text-only inference), CatalytOne$^\Delta$ (graph-only 
inference), and CatalytOne (multimodal inference) consistently 
outperform the language-model-based baselines. On OC20, 
CatalytOne* achieves an MAE of $0.482$\,eV and an $R^2$ of $0.792$, 
while multimodal inference further improves these metrics to 
$0.427$\,eV and $0.818$, respectively. Similar trends are observed 
on OC20-Dense.

As reported in \cref{tab-2}, although EquiformerV2 performs best 
among graph-based baselines, CatalytOne achieves superior accuracy 
without additional training data. These results demonstrate that 
multimodal training effectively integrates 3D geometric information 
into language representations, benefiting both unimodal and multimodal 
inference, while joint textual and structural information yields 
the highest accuracy, highlighting the importance of cross-modal 
alignment and fusion.

\begin{table*}[t]
\centering
\vspace{-0.9cm}
\caption{Inverse design performance of CatalytOne and baseline methods, together with structural constraint violation rates in the generated CIF files.}
\label{tab:mode_results_constraints_4}
\small
\resizebox{\textwidth}{!}{%
\begin{tabular}{l|l|ccccc}
\toprule
& & \multicolumn{1}{c}{Design Performance}
& \multicolumn{4}{c}{Structural Constraints} \\
\cmidrule(lr){3-3}
\cmidrule(lr){4-7}
\textbf{Category}
& \textbf{Method}
& \textbf{Success Rate (\%) ($\uparrow$)}
& \textbf{PF (\%) ($\downarrow$)}
& \textbf{VF (\%) ($\downarrow$)}
& \textbf{CM (\%) ($\downarrow$)}
& \textbf{PV (\%) ($\downarrow$)} \\
\midrule

\multirow{6}{*}{Conventional}
& DiffCSP      & $58.6$ & $36.7$ & $36.2$ & $42.4$ & $46.3$ \\
& CrystalFlow & $68.3$ & $29.5$ & $33.9$ & $36.8$ & $39.1$ \\
& CrysText     & $65.4$ & $27.9$ & $30.5$ & $33.9$ & $35.7$ \\
& CrysText-RL  & $66.1$ & $26.6$ & $28.3$ & $32.8$ & $33.9$ \\
& CatDRX       & $66.8$ & $16.7$ & $19.4$ & $23.2$ & $25.7$ \\
& MAGECS       & $72.2$ & $12.8$ & $13.6$ & $17.1$ & $19.4$ \\
& {UniMate }      & $71.1$ & $13.2$ & $13.9$ & $17.6$ & $20.0$ \\
& {UniGenX}       & $68.2$ & $13.8$ & $14.3$ & $17.9$ & $20.2$ \\
\midrule

\multirow{2}{*}{CatalytOne}
& CatalytOne (DC+MM)
& $73.1$ & $9.6$ & $10.3$ & $15.2$ & $16.4$ \\
& CatalytOne (Uni+UM)
& $74.7$ & $5.6$ & $8.4$ & $11.8$ & $12.4$ \\

& CatalytOne (Uni+MM)
& \best{$79.6$} & \best{$4.8$} & \best{$6.4$} & \best{$9.8$} & \best{$10.2$} \\
\bottomrule
\end{tabular}%
}
\end{table*}

\begin{table}[t]
\centering
\caption{Ablation results of GRPO and reward functions in the stage 2.}
\label{tab:mode_results_constraints}
\renewcommand{\arraystretch}{1.12}
\setlength{\tabcolsep}{2.5pt}
\scriptsize
\resizebox{\columnwidth}{!}{%
\begin{tabular}{llccccc}
\toprule
& & \multicolumn{1}{c}{Prediction}
& \multicolumn{4}{c}{Structural Constraints} \\
\cmidrule(lr){3-3}
\cmidrule(lr){4-7}

\textbf{Stage}
& \textbf{Mode}
& \textbf{SR (\%) $\uparrow$}
& \textbf{PF (\%) $\downarrow$}
& \textbf{VF (\%) $\downarrow$}
& \textbf{CM (\%) $\downarrow$}
& \textbf{PV (\%) $\downarrow$} \\
\midrule

\multicolumn{1}{c|}{Stage 1}
& \multicolumn{1}{l|}{No reward}
& 71.2 & 14.2 & 18.5 & 22.8 & 23.4 \\
\midrule

\multicolumn{1}{c|}{\multirow{4}{*}{Stage 2}}
& \multicolumn{1}{l|}{+ Parse}
& 72.9 & 1.0 & 16.7 & 19.2 & 21.3 \\

\multicolumn{1}{c|}{}
& \multicolumn{1}{l|}{+ Parse + Valid}
& 74.4 & 1.2 & 2.1 & 15.0 & 17.2 \\

\multicolumn{1}{c|}{}
& \multicolumn{1}{l|}{+ Parse + Valid + Comp}
& 77.2 & 2.0 & 2.6 & 4.6 & 16.4 \\

\multicolumn{1}{c|}{}
& \multicolumn{1}{l|}{Full}
&  $79.6$ & $4.8$ & $6.4$ & $9.8$ & $10.2$ \\
\bottomrule
\end{tabular}%
}
\end{table}

\subsection{Test of Generation–prediction synergy under missing-structure settings.}

A key advantage of language models is their ability to partially bypass explicit atomistic structures. While CatalytOne supports text-only inference, optimal performance typically relies on configuration strings containing local neighbor information. To improve prediction under structure-missing scenarios, we leverage the multimodal LLM to generate configuration text solely from adsorbate and catalyst information, deriving the final configuration segment from the first two text segments.

Specifically, we fine-tune the LLM on CIF files of relaxed OC20 structures, enabling it to autoregressively generate indicative CIFs conditioned on ``adsorbate + catalyst composition + Miller indices'' (see Fig.~\ref{fig-2}). The 3D structures are then extracted from these CIFs and fed into EquiformerV2, enabling CatalytOne to perform multimodal inference even when the ground-truth structures are unavailable.

To quantify the benefit of this strategy, we sample 66 adsorbate--catalyst pairs from OC20-Dense and generate multiple candidate CIFs per pair, yielding 5,141 possible adsorption configurations. We evaluate performance using the Prediction Inclusion Ratio (PIR):
\begin{equation}
PIR[\%] = \frac{N_{in\text{-}range}}{N_{total}} \times 100,
\end{equation}
where $N_{in\text{-}range}$ denotes the number of predictions falling within a target energy range.

Experimental results show that, compared to using only the first two text segments, incorporating LLM-generated configuration strings nearly doubles the PIR. This indicates that, even when the generated CIFs are merely indicative structures, the local neighborhood chemical information they preserve is sufficient to substantially improve the reliability and practical utility of CatalytOne for relaxed adsorption-energy prediction. From a reverse perspective, these findings further suggest that CatalytOne possesses a preliminary capability for inverse design and structural inference.

\subsection{Inverse Desig Comparison with Baselines and the Decoupled Paradigm}
\label{subsec:baseline_compare_qecatalyticv2}

For a fair evaluation, we retrain DiffCSP~\cite{jiao2023diffcsp},
CrystalFlow~\cite{luo2025crystalflow},
CrysText and CrysText-RL~\cite{mohanty2026crystext},
CatDRX~\cite{kengkanna2025catdrx},
and MAGECS~\cite{song2025magecs}
using the same dataset and preprocessing pipeline as CatalytOne.
Table~\ref{tab:mode_results_constraints_4} reports the inverse-design
success rate and four structural constraint violation rates:
parse failure (PF), validity failure (VF), composition mismatch
(CM), and physical violation (PV). A design is considered successful
if its property deviation from the target is below a predefined
threshold and it passes independent UMA validation.

CatalytOne outperforms all conventional baselines, achieving the
highest success rate of $79.6\%$ and the lowest PF, VF, CM, and PV
rates of $4.8\%$, $6.4\%$, $9.8\%$, and $10.2\%$, respectively.

Under the same multimodal iterative setting, CatalytOne (Uni+MM)
improves the success rate from $73.1\%$ to $79.6\%$ over the
decoupled variant (DC+MM), while reducing all structural constraint
violation rates. These results suggest that unified property
prediction and structure generation within a shared parameter and
representation space can mitigate generator--evaluator mismatch,
improving inverse-design performance and structural quality.

Under the unified architecture, multimodal feedback (Uni+MM)
further improves the success rate from $74.7\%$ to $79.6\%$
over text-only feedback (Uni+UM), while reducing all violation
rates. This suggests that directly encoding candidate CIF
structures with EquiformerV2 helps preserve spatial information
potentially lost during textualization, thereby improving
iterative inverse design.

\subsection{Ablation Study of GRPO and Reward Functions}
\label{subsec:grpo_ablation}

We progressively introduce different reward components to evaluate the effects of GRPO on inverse-design success and CIF generation quality, as shown in Table~\ref{tab:mode_results_constraints}. Here, SR denotes the inverse-design success rate, while PF, VF, CM, and PV represent parse failure, structural invalidity, composition mismatch, and physical constraint violation rates, respectively.

Without reward optimization, the model achieves an SR of $71.2\%$ but exhibits substantial structural errors. Adding the parseability reward reduces PF from $14.2\%$ to $1.0\%$. Incorporating the structural validity reward further lowers VF to $2.1\%$ and increases SR to $74.4\%$. With the composition consistency reward, CM decreases to $4.6\%$, while SR improves to $77.2\%$.

The full reward function jointly considers parseability, structural validity, composition consistency, and physical plausibility, achieving the highest SR of $79.6\%$. These results demonstrate the complementary effects of the reward components and show that GRPO improves both the structural and physical quality of generated CIFs and the inverse-design capability of the model.

\section{Conclusion and Discussion}

In this work, we propose CatalytOne, a unified multimodal 
framework for adsorption energy prediction and inverse design 
on catalytic surfaces. Following the paradigm of ``graph as 
perception, language as interface,'' CatalytOne integrates 
EquiformerV2 and Qwen2.5 to encode 3D atomic structures and 
language, respectively. By constructing a shared graph--semantic 
latent space, CatalytOne jointly models structural information, 
textual descriptions, continuous properties, and CIF sequences.

Benchmark experiments show that CatalytOne outperforms both 
text-based and equivariant graph neural network baselines, 
including GAP-CatBERTa and EquiformerV2. For inverse design, 
CatalytOne surpasses conventional baselines and decoupled 
frameworks in CIF parseability, structural validity, compositional 
consistency, and physical plausibility. These results suggest 
that unified property prediction and structure generation can 
improve the consistency and reliability of the 
generation--evaluation loop.

Despite its promising performance, CatalytOne remains 
computationally expensive due to its large parameter scale. 
Future work will extend CatalytOne to more complex multitask 
scenarios and incorporate experimental data and literature-derived knowledge to enhance its applicability to real-world materials 
discovery, while exploring its potential as a scientific 
multimodal foundation model.

\section {Acknowledgments}

This work was supported in part by the Zhongguancun Academy
Project (No. 02012501) and in part by the National Natural
Science Foundation of China (No. 62506357).

\newpage
\newpage
\bibliography{aaai2027}

\newpage
\appendix
\onecolumn

\section*{Appendix for CatalytOne: Multimodal Large Language Models of
Adsorption Configuration in Catalysis}

\startcontents[app]

\section*{Appendix Contents}
\printcontents[app]{}{1}[3]{}

\newpage
\section{Algorithmic Procedure of CatalytOne}

This section presents the algorithmic procedures for training and inference in CatalytOne. 
The framework integrates an $E(3)$-equivariant geometric encoder with a multimodal large language model (LLM) to predict relaxed adsorption energies, align graph--text representations, and support structure completion through CIF generation.



\subsection{Multimodal Supervised Training}

Algorithm~\ref{alg:catalytone_sft} presents the multimodal
supervised training procedure of CatalytOne. The procedure consists
of three consecutive stages. First, graph and text representations are
aligned through contrastive learning while the language model is
frozen. Second, all model components are jointly optimized on
property-prediction and structure-generation tasks using MMTG-Loss.
Finally, the geometric encoder and projection layer are frozen, and
the language model is instruction-tuned to perform energy prediction,
CIF completion, and inverse generation under different modality
combinations.

\begin{algorithm}[H]
\caption{Multimodal Supervised Training of CatalytOne}
\label{alg:catalytone_sft}
\small
\begin{algorithmic}[1]

\STATE \textbf{Input:}
Alignment dataset $\mathcal{D}_{\mathrm{align}}$,
multimodal dataset $\mathcal{D}_{\mathrm{multi}}$,
and instruction dataset $\mathcal{D}_{\mathrm{inst}}$
\hfill{\scriptsize\itshape // training datasets}

\STATE Geometric encoder $g_{\phi}$, multimodal LLM $f_{\theta}$,
and projection layer $W$
\hfill{\scriptsize\itshape // multimodal backbone}

\STATE Regression head $h_{\mathrm{reg}}$,
autoregressive head $h_{\mathrm{ar}}$,
temperature $\tau$, and gating coefficient $\lambda$
\hfill{\scriptsize\itshape // heads and hyperparameters}

\STATE \textbf{Output:}
Supervised model parameters
$(\phi,\theta,W,h_{\mathrm{reg}},h_{\mathrm{ar}})$

\vspace{3pt}
\STATE \textbf{Stage 1: Graph--Text Contrastive Alignment}

\STATE Freeze $\theta$, $h_{\mathrm{reg}}$, and $h_{\mathrm{ar}}$
\hfill{\scriptsize\itshape // preserve language representations}

\FOR{each minibatch
$\mathcal{B}\subset\mathcal{D}_{\mathrm{align}}$}

    \FOR{each graph--text pair $(G_i,s_i)\in\mathcal{B}$}

        \STATE $z_i^{g}\leftarrow
        \textsc{Pool}\!\left(g_{\phi}(G_i)\right)$
        \hfill{\scriptsize\itshape // system-level graph embedding}

        \STATE $\widetilde{z}_i^{g}\leftarrow
        \textsc{Normalize}\!\left(Wz_i^{g}\right)$
        \hfill{\scriptsize\itshape // project into LLM space}

        \STATE $z_i^{t}\leftarrow
        \textsc{Normalize}\!\left(
        \textsc{TextEnc}(f_{\theta},s_i)\right)$
        \hfill{\scriptsize\itshape // no LLM gradient}

    \ENDFOR

    \STATE $\mathcal{L}_{\mathrm{align}}\leftarrow
    \textsc{InfoNCE}
    \left(\{\widetilde{z}_i^{g}\},
          \{z_i^{t}\};\tau\right)$
    \hfill{\scriptsize\itshape // align paired modalities}

    \STATE Update $(\phi,W)$ using
    $\nabla\mathcal{L}_{\mathrm{align}}$
    \hfill{\scriptsize\itshape // optimize graph-side modules}

\ENDFOR

\vspace{3pt}
\STATE \textbf{Stage 2: Multimodal Joint Pretraining}

\STATE Unfreeze all model parameters
\hfill{\scriptsize\itshape // enable end-to-end fusion}

\FOR{each minibatch
$\mathcal{B}\subset\mathcal{D}_{\mathrm{multi}}$}

    \STATE Initialize
    $L_{\mathrm{MAE}}\leftarrow 0$ and
    $L_{\mathrm{CE}}\leftarrow 0$
    \hfill{\scriptsize\itshape // reset multitask losses}

    \FOR{each multimodal task instance
    $(G_i,x_i,a_i,t_i)\in\mathcal{B}$}

        \STATE $\widetilde{z}_i^{g}\leftarrow
        W\,\textsc{Pool}\!\left(g_{\phi}(G_i)\right)$
        \hfill{\scriptsize\itshape // encode 3D structure}

        \STATE $H_i\leftarrow
        \textsc{Fuse}(f_{\theta};x_i,\widetilde{z}_i^{g})$
        \hfill{\scriptsize\itshape // graph--text fusion}

        \IF{$t_i=\mathrm{regression}$}

            \STATE $\widehat{e}_i\leftarrow
            h_{\mathrm{reg}}(H_i)$
            \hfill{\scriptsize\itshape // predict relaxed energy}

            \STATE $L_{\mathrm{MAE}}\leftarrow
            L_{\mathrm{MAE}}+
            \lVert\widehat{e}_i-a_i\rVert_1$
            \hfill{\scriptsize\itshape // regression objective}

        \ELSE

            \STATE $L_{\mathrm{CE}}\leftarrow
            L_{\mathrm{CE}}+
            \textsc{CE}\!\left(h_{\mathrm{ar}}(H_i),a_i\right)$
            \hfill{\scriptsize\itshape // text or CIF generation}

        \ENDIF

    \ENDFOR

    \STATE Average $L_{\mathrm{MAE}}$ and $L_{\mathrm{CE}}$
    over their corresponding task instances
    \hfill{\scriptsize\itshape // batch normalization}

    \STATE $L_{\max}\leftarrow
    \max(L_{\mathrm{MAE}},L_{\mathrm{CE}})$
    \hfill{\scriptsize\itshape // dominant task loss}

    \STATE $L_{\min}\leftarrow
    \min(L_{\mathrm{MAE}},L_{\mathrm{CE}})$
    \hfill{\scriptsize\itshape // auxiliary task loss}

    \STATE $\mathcal{L}_{\mathrm{MMTG}}\leftarrow
    L_{\max}\bigl(2+\lambda\tanh(L_{\min})\bigr)$
    \hfill{\scriptsize\itshape // adaptive multitask gating}

    \STATE Update
    $(\phi,\theta,W,h_{\mathrm{reg}},h_{\mathrm{ar}})$
    using $\nabla\mathcal{L}_{\mathrm{MMTG}}$
    \hfill{\scriptsize\itshape // joint parameter update}

\ENDFOR

\vspace{3pt}
\STATE \textbf{Stage 3: Instruction Fine-Tuning}

\STATE Freeze $g_{\phi}$ and $W$
\hfill{\scriptsize\itshape // preserve geometric alignment}

\STATE Optimize $\theta$ and $h_{\mathrm{ar}}$
\hfill{\scriptsize\itshape // improve instruction following}

\FOR{each minibatch
$\mathcal{B}\subset\mathcal{D}_{\mathrm{inst}}$}

    \FOR{each instruction--response pair
    $(x_j,a_j)\in\mathcal{B}$}

        \STATE Construct graph--text or text-only instruction input
        \hfill{\scriptsize\itshape // format task prompt}

        \STATE $\mathcal{L}_{\mathrm{IFT}}^{(j)}
        \leftarrow
        -\sum_{t=1}^{|a_j|}
        \log p_{\theta}
        (a_{j,t}\mid x_j,a_{j,<t})$
        \hfill{\scriptsize\itshape // teacher-forced token loss}

    \ENDFOR

    \STATE Update $(\theta,h_{\mathrm{ar}})$ to minimize
    $\sum_j\mathcal{L}_{\mathrm{IFT}}^{(j)}$
    \hfill{\scriptsize\itshape // instruction tuning}

\ENDFOR

\STATE \textbf{return}
$(\phi,\theta,W,h_{\mathrm{reg}},h_{\mathrm{ar}})$

\end{algorithmic}
\end{algorithm}

\subsection{GRPO-Based Structural-Quality Fine-Tuning}

Algorithm~\ref{alg:catalytone_grpo} presents the reinforcement
fine-tuning procedure used to improve the structural quality of
generated CIF files. Starting from the supervised generation policy,
CatalytOne samples a group of candidate CIFs for each conditional
prompt and evaluates them using a composite reward that measures
compositional consistency, CIF parseability, structural validity, and
physical plausibility. Group-relative advantages are then computed
from the normalized rewards, and the generation policy is optimized
with KL regularization against a frozen reference policy.

\begin{algorithm}[H]
\caption{GRPO Fine-Tuning for CIF Structural Quality}
\label{alg:catalytone_grpo}
\small
\begin{algorithmic}[1]

\STATE \textbf{Input:}
GRPO prompt set $\mathcal{D}_{\mathrm{RL}}$,
supervised policy $\pi_{\mathrm{SFT}}$,
group size $K$, KL coefficient $\beta$,
and constant $\epsilon$
\hfill{\scriptsize\itshape // prompts and GRPO hyperparameters}

\STATE Reward weights
$(\omega_{\mathrm{comp}},\omega_{\mathrm{parse}},
\omega_{\mathrm{valid}},\omega_{\mathrm{phys}})
=(0.60,0.20,0.10,0.10)$
\hfill{\scriptsize\itshape // structural reward weights}

\STATE Initialize
$\pi_{\Theta}\leftarrow\pi_{\mathrm{SFT}}$
\hfill{\scriptsize\itshape // current generation policy}

\STATE Initialize
$\pi_{\mathrm{ref}}\leftarrow
\textsc{StopGrad}(\pi_{\mathrm{SFT}})$
\hfill{\scriptsize\itshape // frozen reference policy}

\STATE \textbf{Output:}
Structurally refined CIF-generation policy $\pi_{\Theta}$

\vspace{3pt}

\FOR{each minibatch
$\mathcal{B}\subset\mathcal{D}_{\mathrm{RL}}$}

    \STATE $\mathcal{L}_{\mathrm{batch}}\leftarrow 0$
    \hfill{\scriptsize\itshape // reset batch objective}

    \FOR{each conditional prompt $x\in\mathcal{B}$}

        \STATE $\{c^{(1)},\ldots,c^{(K)}\}
        \sim\pi_{\Theta}(\cdot\mid x)$
        \hfill{\scriptsize\itshape // sample a group of CIFs}

        \FOR{$k=1,\ldots,K$}

            \STATE $R_{\mathrm{comp}}^{(k)}
            \leftarrow
            \textsc{CompositionReward}(x,c^{(k)})$
            \hfill{\scriptsize\itshape // check elements and atom counts}

            \STATE $R_{\mathrm{parse}}^{(k)}
            \leftarrow
            \textsc{ParseReward}(c^{(k)})$
            \hfill{\scriptsize\itshape // check CIF parseability}

            \STATE $R_{\mathrm{valid}}^{(k)}
            \leftarrow
            \textsc{ValidityReward}(c^{(k)})$
            \hfill{\scriptsize\itshape // check structural fields}

            \STATE $R_{\mathrm{phys}}^{(k)}
            \leftarrow
            \textsc{PhysicalReward}(c^{(k)})$
            \hfill{\scriptsize\itshape // check physical plausibility}

            \STATE $r_k\leftarrow
            \omega_{\mathrm{comp}}R_{\mathrm{comp}}^{(k)}
            +\omega_{\mathrm{parse}}R_{\mathrm{parse}}^{(k)}
            +\omega_{\mathrm{valid}}R_{\mathrm{valid}}^{(k)}
            +\omega_{\mathrm{phys}}R_{\mathrm{phys}}^{(k)}$
            \hfill{\scriptsize\itshape // composite CIF reward}

        \ENDFOR

        \STATE $\mu\leftarrow
        \dfrac{1}{K}\sum_{k=1}^{K}r_k$
        \hfill{\scriptsize\itshape // group reward mean}

        \STATE $\sigma\leftarrow
        \sqrt{
        \dfrac{1}{K}\sum_{k=1}^{K}(r_k-\mu)^2+\epsilon}$
        \hfill{\scriptsize\itshape // stabilized reward deviation}

        \FOR{$k=1,\ldots,K$}

            \STATE $A_k\leftarrow
            \dfrac{r_k-\mu}{\sigma}$
            \hfill{\scriptsize\itshape // group-relative advantage}

        \ENDFOR

        \STATE $\mathcal{L}_{\mathrm{GRPO}}(x)\leftarrow
        -\dfrac{1}{K}\sum_{k=1}^{K}
        \left[
        A_k\log\pi_{\Theta}(c^{(k)}\mid x)
        -\beta D_{\mathrm{KL}}
        (\pi_{\Theta}\Vert\pi_{\mathrm{ref}})
        \right]$
        \hfill{\scriptsize\itshape // reward maximization with KL control}

        \STATE $\mathcal{L}_{\mathrm{batch}}\leftarrow
        \mathcal{L}_{\mathrm{batch}}
        +\mathcal{L}_{\mathrm{GRPO}}(x)$
        \hfill{\scriptsize\itshape // accumulate prompt losses}

    \ENDFOR

    \STATE Update $\Theta$ to minimize
    $\mathcal{L}_{\mathrm{batch}}/|\mathcal{B}|$
    \hfill{\scriptsize\itshape // refine the generation policy}

\ENDFOR

\STATE \textbf{return} $\pi_{\Theta}$

\end{algorithmic}
\end{algorithm}
\newpage
\subsection{Property Prediction under Missing Structures}

Algorithm~\ref{alg:catalytone_missing} describes the auxiliary
property-prediction procedure used when the three-dimensional
structure or part of the structured catalyst description is unavailable.
CatalytOne first generates candidate CIF files from the available
textual segments. Valid candidates are converted into local adsorption
configuration strings, which are then combined with the observed
information to construct complete three-part descriptions. The
completed descriptions provide additional configurational context for
adsorption adsorption prediction.

\begin{algorithm}[H]
\caption{CatalytOne Prediction under Missing-Structure Settings}
\label{alg:catalytone_missing}
\small
\begin{algorithmic}[1]

\STATE \textbf{Input:}
Partial three-part description $s^{1:q}$, where $q\in\{1,2\}$;
trained CatalytOne model $\mathcal{M}$;
number of candidates $K$
\hfill{\scriptsize\itshape // incomplete catalyst information}

\STATE \textbf{Output:}
Completed descriptions
$\mathcal{S}_{\mathrm{comp}}$
and predicted energies
$\widehat{\mathcal{E}}$
\hfill{\scriptsize\itshape // candidate energy predictions}

\STATE $\mathcal{S}_{\mathrm{comp}}\leftarrow\varnothing$,
$\widehat{\mathcal{E}}\leftarrow\varnothing$
\hfill{\scriptsize\itshape // initialize valid outputs}

\vspace{3pt}

\STATE Construct CIF-generation prompt
$x_{\mathrm{cif}}\leftarrow
\textsc{FormatPrompt}(s^{1:q})$
\hfill{\scriptsize\itshape // preserve available text segments}

\STATE $\{c^{(1)},\ldots,c^{(K)}\}
\sim p_{\mathcal{M}}(\cdot\mid x_{\mathrm{cif}})$
\hfill{\scriptsize\itshape // generate candidate CIF files}

\FOR{$k=1,\ldots,K$}

    \STATE $(v_k,G^{(k)})\leftarrow
    \textsc{ParseCIF}(c^{(k)})$
    \hfill{\scriptsize\itshape // recover atoms and coordinates}

    \IF{$v_k=\mathrm{false}$}

        \STATE \textbf{continue}
        \hfill{\scriptsize\itshape // discard unparsable CIF}

    \ENDIF

    \STATE $\mathcal{N}^{(k)}\leftarrow
    \textsc{FindNeighbors}(G^{(k)})$
    \hfill{\scriptsize\itshape // identify local adsorption environment}

    \STATE $s_{\mathrm{conf}}^{(k)}\leftarrow
    \textsc{SerializeConfig}(\mathcal{N}^{(k)})$
    \hfill{\scriptsize\itshape // encode primary and secondary neighbors}

    \STATE $\widetilde{s}^{(k)}\leftarrow
    \textsc{CompleteString}
    (s^{1:q},G^{(k)},s_{\mathrm{conf}}^{(k)})$
    \hfill{\scriptsize\itshape // construct three-part description}

    \STATE $x_{\mathrm{pred}}^{(k)}\leftarrow
    \textsc{EnergyPrompt}(\widetilde{s}^{(k)})$
    \hfill{\scriptsize\itshape // formulate prediction instruction}

    \STATE $H^{(k)}\leftarrow
    \textsc{TextEnc}(f_{\theta},x_{\mathrm{pred}}^{(k)})$
    \hfill{\scriptsize\itshape // use generated configuration context}

    \STATE $\widehat{e}^{(k)}\leftarrow
    h_{\mathrm{reg}}(H^{(k)})$
    \hfill{\scriptsize\itshape // predict relaxed energy}

    \STATE $\mathcal{S}_{\mathrm{comp}}\leftarrow
    \mathcal{S}_{\mathrm{comp}}\cup
    \{\widetilde{s}^{(k)}\}$
    \hfill{\scriptsize\itshape // retain completed description}

    \STATE $\widehat{\mathcal{E}}\leftarrow
    \widehat{\mathcal{E}}\cup
    \{\widehat{e}^{(k)}\}$
    \hfill{\scriptsize\itshape // retain candidate prediction}

\ENDFOR

\IF{$\widehat{\mathcal{E}}=\varnothing$}

    \STATE $\widehat{e}_{\mathrm{text}}\leftarrow
    \textsc{PredictEnergy}(\mathcal{M},s^{1:q})$
    \hfill{\scriptsize\itshape // fall back to partial-text inference}

    \STATE $\widehat{\mathcal{E}}\leftarrow
    \{\widehat{e}_{\mathrm{text}}\}$
    \hfill{\scriptsize\itshape // ensure a valid prediction}

\ENDIF

\STATE \textbf{return}
$\mathcal{S}_{\mathrm{comp}},
\widehat{\mathcal{E}}$

\end{algorithmic}
\end{algorithm}

Here, $s^{1:q}$ denotes the available prefix of the three-part
representation. When $q=2$, the adsorbate and surface-composition
segments are available, whereas the adsorption-configuration segment
is missing. When $q=1$, only the adsorbate segment is provided.
The generated CIF is used to recover local chemical-neighborhood
information and is not treated as an exact relaxed structure.
\newpage
\subsection{Multimodal Closed-Loop Inverse Design}

Algorithm~\ref{alg:catalytone_inverse} describes the multimodal
closed-loop inverse-design procedure of CatalytOne. Given a target
chemical composition and relaxed energy, the model first generates a
group of candidate CIF structures and then evaluates their properties
using its own multimodal prediction branch. The candidate with the
smallest target-energy error is selected. If the target tolerance is
not satisfied, its three-dimensional geometry is encoded by
EquiformerV2 and supplied as structural context for the next
generation round. This generation--prediction loop continues until a
successful structure is obtained or the maximum number of iterations
is reached.

\begin{algorithm}[H]
\caption{Multimodal Closed-Loop Inverse Design with CatalytOne}
\label{alg:catalytone_inverse}
\small
\begin{algorithmic}[1]

\STATE \textbf{Input:}
Target composition $m$, target energy $e^{*}$,
trained CatalytOne model $\mathcal{M}$,
group size $K$, maximum iterations $T$,
and tolerance $\delta$
\hfill{\scriptsize\itshape // inverse-design conditions}

\STATE \textbf{Output:}
Best generated CIF $c^{*}$ and predicted energy $\widehat{e}^{*}$

\STATE $z_{\mathrm{ctx}}\leftarrow\varnothing$,
$c^{*}\leftarrow\varnothing$,
$\Delta^{*}\leftarrow+\infty$
\hfill{\scriptsize\itshape // initialize structural context}

\vspace{3pt}

\FOR{$r=1,\ldots,T$}

    \STATE $x_r\leftarrow
    \textsc{DesignPrompt}(m,e^{*},z_{\mathrm{ctx}})$
    \hfill{\scriptsize\itshape // build generation condition}

    \STATE $\{c_r^{(1)},\ldots,c_r^{(K)}\}
    \sim p_{\mathcal{M}}(\cdot\mid x_r)$
    \hfill{\scriptsize\itshape // generate candidate CIFs}

    \STATE $\mathcal{C}_{r}\leftarrow\varnothing$
    \hfill{\scriptsize\itshape // initialize valid candidates}

    \FOR{$k=1,\ldots,K$}

        \STATE $(v_k,G_r^{(k)})\leftarrow
        \textsc{ParseCIF}(c_r^{(k)})$
        \hfill{\scriptsize\itshape // recover periodic atomic graph}

        \IF{$v_k=\mathrm{false}$}

            \STATE \textbf{continue}
            \hfill{\scriptsize\itshape // discard invalid CIF}

        \ENDIF

        \STATE $s_r^{(k)}\leftarrow
        \textsc{StructureToString}(G_r^{(k)})$
        \hfill{\scriptsize\itshape // obtain catalyst description}

        \STATE $\widetilde{z}_r^{(k)}\leftarrow
        W\,\textsc{Pool}\!\left(g_{\phi}(G_r^{(k)})\right)$
        \hfill{\scriptsize\itshape // encode candidate geometry}

        \STATE $H_r^{(k)}\leftarrow
        \textsc{Fuse}
        (f_{\theta};s_r^{(k)},\widetilde{z}_r^{(k)})$
        \hfill{\scriptsize\itshape // multimodal property evaluation}

        \STATE $\widehat{e}_r^{(k)}\leftarrow
        h_{\mathrm{reg}}(H_r^{(k)})$
        \hfill{\scriptsize\itshape // predict relaxed energy}

        \STATE $\Delta_r^{(k)}\leftarrow
        \left|\widehat{e}_r^{(k)}-e^{*}\right|$
        \hfill{\scriptsize\itshape // compute target-energy error}

        \STATE $\mathcal{C}_{r}\leftarrow
        \mathcal{C}_{r}\cup
        \{(c_r^{(k)},G_r^{(k)},
        \widehat{e}_r^{(k)},\Delta_r^{(k)})\}$
        \hfill{\scriptsize\itshape // retain evaluated candidate}

    \ENDFOR

    \IF{$\mathcal{C}_{r}=\varnothing$}

        \STATE $z_{\mathrm{ctx}}\leftarrow\varnothing$
        \hfill{\scriptsize\itshape // restart without graph feedback}

        \STATE \textbf{continue}

    \ENDIF

    \STATE $(\bar{c}_r,\bar{G}_r,\bar{e}_r,\bar{\Delta}_r)
    \leftarrow
    \arg\min_{(c,G,\widehat{e},\Delta)\in\mathcal{C}_{r}}
    \Delta$
    \hfill{\scriptsize\itshape // select round-best candidate}

    \IF{$\bar{\Delta}_r<\Delta^{*}$}

        \STATE
        $(c^{*},\widehat{e}^{*},\Delta^{*})
        \leftarrow
        (\bar{c}_r,\bar{e}_r,\bar{\Delta}_r)$
        \hfill{\scriptsize\itshape // update global best}

    \ENDIF

    \IF{$\Delta^{*}\leq\delta$}

        \STATE \textbf{return}
        $(c^{*},\widehat{e}^{*})$
        \hfill{\scriptsize\itshape // target condition satisfied}

    \ENDIF

    \STATE $z_{\mathrm{ctx}}\leftarrow
    W\,\textsc{Pool}\!\left(g_{\phi}(\bar{G}_r)\right)$
    \hfill{\scriptsize\itshape // encode best 3D candidate}

    \STATE $z_{\mathrm{ctx}}\leftarrow
    \textsc{StopGrad}(z_{\mathrm{ctx}})$
    \hfill{\scriptsize\itshape // feedback without parameter update}

\ENDFOR

\STATE \textbf{return}
$(c^{*},\widehat{e}^{*})$
\hfill{\scriptsize\itshape // return best structure found}

\end{algorithmic}
\end{algorithm}

Here, $\delta$ denotes the predefined target-energy tolerance used
to determine whether an inverse-design trial is successful.
The structural context $z_{\mathrm{ctx}}$ is empty in the first
iteration. In subsequent iterations, it is obtained by encoding the
best candidate from the preceding round using EquiformerV2 and the
graph--language projection layer. No model parameters are updated
during this procedure.

\newpage
\subsection{Data format and structure-to-string conversion}
\label{app:data_format}
\begin{wrapfigure}{r}{0.48\textwidth}
    \centering
    \vspace{-0.2cm}
    \includegraphics[width=0.48\textwidth]{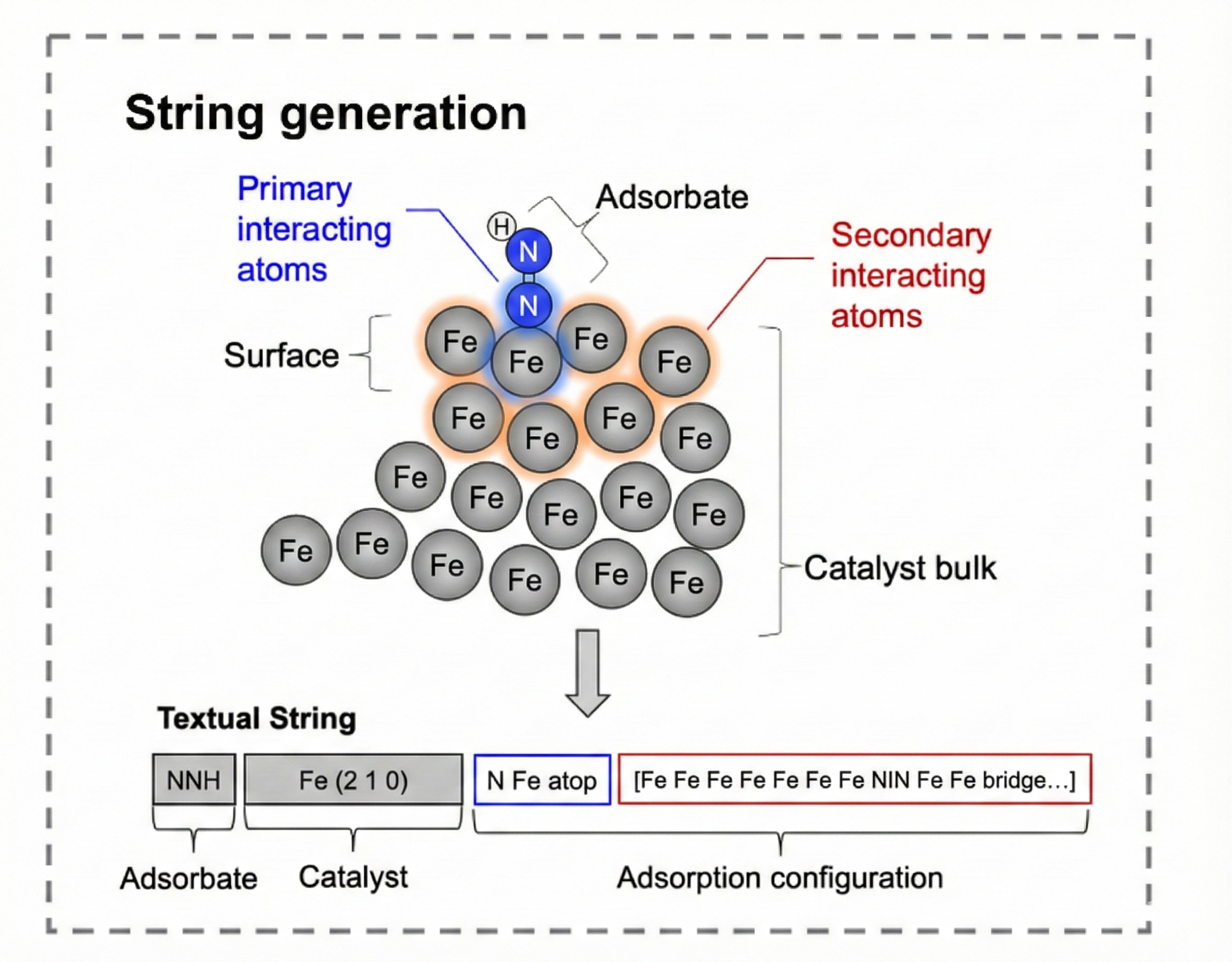}
    \vspace{-0.2cm}
    \caption{The figure shows the textualization process of a catalytic system and the components of an institutionalized text.}
    \label{fig-abat}
    \vspace{-0.3cm}
\end{wrapfigure}
The text input in this study strictly follows the three-part string format proposed in the original CatBERTa paper. We convert valid structures from the OC20 and OC20-Dense datasets into text strings, as shown in \cref{fig-abat}. The text input is organized into three segments: the adsorbate, the catalyst surface, and the adsorption configuration.

The adsorbate segment contains only its element symbols. The catalyst surface segment consolidates the overall catalyst composition and its Miller indices; both are obtained from the existing metadata of the OC20 dataset. The third segment, the adsorption configuration, is expressed by identifying the primary and secondary interacting atoms, a strategy validated in prior work to be effective for energy prediction.

\section{Extended Comparison and Theoretical Properties of MMTG-Loss}
\label{appendix:mmtg_vs_others}

\subsection{Problem setting.}
We consider multitask optimization with two heterogeneous objectives: a regression loss $L_{\mathrm{MAE}}$ and a classification/generation loss $L_{\mathrm{CE}}$. A standard baseline is the linear weighted sum
\begin{equation}
\mathcal{L}_{\mathrm{plain}}=\lambda L_{\mathrm{MAE}}+L_{\mathrm{CE}},
\end{equation}
which is simple but often sensitive to loss-scale mismatch and stage-dependent convergence rates.

\subsection{Definition of MMTG-Loss.}
We define
\begin{equation}
L_{\max}=\max(L_{\mathrm{MAE}},L_{\mathrm{CE}}),\quad
L_{\min}=\min(L_{\mathrm{MAE}},L_{\mathrm{CE}}),
\end{equation}
and propose the Max--Min Tanh-Gated Loss (MMTG-Loss):
\begin{equation}
\mathcal{L}_{\mathrm{MMTG}}=L_{\max}\Bigl(2+\lambda\tanh(L_{\min})\Bigr),\quad \lambda\in(0,1].
\end{equation}
MMTG-Loss is \emph{difficulty-aware}: the currently larger loss dominates optimization, while the smaller loss smoothly gates the global scaling through a bounded nonlinearity.

\subsection{Horizontal Comparison with Multitask Balancing Methods}

We compare MMTG-Loss with representative multitask balancing strategies:  
\textbf{GradNorm} (gradient-norm matching),  
\textbf{DWA} (Dynamic Weight Averaging),  
\textbf{PCGrad} (Projected Conflicting Gradient),  
and \textbf{Uncertainty Weighting} (heteroscedastic uncertainty modeling).

\begin{table*}[htp]
\centering
\caption{Horizontal comparison of multitask balancing strategies. ``Extra grad'' indicates whether additional gradient statistics are required. ``Conflict handling'' denotes whether gradient conflicts are explicitly resolved.}
\label{tab:horizontal_compare}
\resizebox{170mm}{!}{
\begin{tabular}{lcccccc}
\toprule
\textbf{Method} & \textbf{Core mechanism} & \textbf{Extra grad} & \textbf{Extra params} & \textbf{Key hypers} & \textbf{Scale sensitivity} & \textbf{Conflict handling} \\
\midrule
Linear sum & Static scalar weighting & No & No & $\lambda$ & High & No \\
GradNorm & Gradient-norm balancing & Yes & No & $\alpha$ & Medium & No \\
DWA & Loss-change temperature & No & No & $T$ & Medium--High & No \\
PCGrad & Gradient projection & Yes & No & Few & Medium & \textbf{Yes} \\
Uncertainty & Learnable task variance & No & \textbf{Yes} & Priors & Medium & No \\
\textbf{MMTG-Loss} & \textbf{Max-dominant + bounded gating} & No & No & $\lambda$ & \textbf{Low} & No \\
\bottomrule
\end{tabular}}
\end{table*}

\paragraph{Discussion.}
MMTG-Loss differs from prior approaches in two primary aspects.
First, it provides \emph{stage-adaptive prioritization} via $L_{\max}$ without requiring auxiliary gradient statistics or additional parameters.
Second, the bounded modulation term $\tanh(L_{\min})\in(0,1)$ reduces sensitivity to raw loss magnitudes, improving robustness when loss scales change (e.g., eV vs.\ meV).
While PCGrad explicitly resolves gradient conflicts, MMTG-Loss stabilizes optimization through difficulty-aware dominance and smooth gating; these strategies may be complementary in practice.

\subsection{Mathematical Properties and Optimization Theory}

Let $a=L_{\mathrm{MAE}}(\theta)$ and $b=L_{\mathrm{CE}}(\theta)$, and define
\[
\mathcal{L}(a,b)=\max(a,b)\Bigl(2+\lambda\tanh(\min(a,b))\Bigr).
\]

\paragraph{Theorem 1 (Monotonicity in Dominant and Secondary Losses).}
For all $a,b \ge 0$:
\begin{enumerate}
    \item $\mathcal{L}(a,b)\text{ is strictly increasing in }L_{\max}.$
    \item $\mathcal{L}(a,b)\text{ is non-decreasing in }L_{\min}.$
\end{enumerate}

\paragraph{Proof.}
Assume $a \ge b$. Then
\[
\mathcal{L}(a,b) = a\Bigl(2 + \lambda \tanh(b)\Bigr).
\]
Taking partial derivatives:
\[
\frac{\partial \mathcal{L}}{\partial a}
= 2 + \lambda \tanh(b) \ge 2,
\quad
\frac{\partial \mathcal{L}}{\partial b}
= a \lambda \operatorname{sech}^2(b) \ge 0.
\]
The case $b \ge a$ follows symmetrically. \hfill$\square$

\paragraph{Theorem 2 (Continuity and Piecewise Differentiability).}
$\mathcal{L}(a,b)$ is continuous everywhere on $\mathbb{R}_{\ge 0}^2$, differentiable on regions $\{a>b\}$ and $\{b>a\}$, and subdifferentiable on the boundary $a=b$.

\paragraph{Proof.}
$\max(\cdot)$, $\min(\cdot)$, and $\tanh(\cdot)$ are continuous and Lipschitz. Differentiability holds except at $a=b$, where subgradients exist. \hfill$\square$

\paragraph{Theorem 3 (Local Lipschitz Continuity).}
If $L_{\mathrm{MAE}}(\theta)$ and $L_{\mathrm{CE}}(\theta)$ are locally Lipschitz in $\theta$, then $\mathcal{L}_{\mathrm{MMTG}}(\theta)$ is also locally Lipschitz.

\paragraph{Proof.}
Lipschitz continuity is preserved under composition of Lipschitz functions. \hfill$\square$

\paragraph{Theorem 4 (Gradient Norm Upper Bound).}
Assume $\|\nabla_\theta L_{\mathrm{MAE}}\|\le G_a$ and $\|\nabla_\theta L_{\mathrm{CE}}\|\le G_b$. Then:
\[
\|\nabla_\theta \mathcal{L}_{\mathrm{MMTG}}\|
\le
\begin{cases}
(2+\lambda)G_a + \lambda L_{\mathrm{MAE}} G_b, & L_{\mathrm{MAE}} \ge L_{\mathrm{CE}},\\[6pt]
(2+\lambda)G_b + \lambda L_{\mathrm{CE}} G_a, & L_{\mathrm{CE}} \ge L_{\mathrm{MAE}}.
\end{cases}
\]

\paragraph{Proof.}
Assume $a \ge b$:
\[
\nabla_\theta \mathcal{L}
= \Bigl(2 + \lambda \tanh(b)\Bigr)\nabla_\theta a
+ a\lambda \operatorname{sech}^2(b)\nabla_\theta b.
\]
Since $\tanh(b)\in[0,1)$ and $\operatorname{sech}^2(b)\le 1$, we obtain
\[
\|\nabla_\theta \mathcal{L}\|
\le (2+\lambda)G_a + \lambda a G_b.
\]
The other case is symmetric. \hfill$\square$

\paragraph{Theorem 5 (Curriculum-Like Optimization Dynamics).}
MMTG-Loss induces an implicit curriculum:
\begin{itemize}
\item When the dominant loss is large, optimization is primarily driven by $L_{\max}$.
\item The secondary loss $L_{\min}$ acts as a bounded positive gating factor, smoothly modulating the emphasis on $L_{\max}$.
\item Near convergence, the bounded modulation helps stabilize joint optimization without encouraging the smaller loss to increase.
\end{itemize}

\paragraph{Proof Sketch.}
Since $\tanh(L_{\min}) \approx 1$ for large $L_{\min}$,
\[
\mathcal{L}_{\mathrm{MMTG}} \approx (2+\lambda)L_{\max}.
\]
As $L_{\min} \to 0$, the scaling approaches $2L_{\max}$. Thus, the modulation remains bounded and always positive, while preserving the dominant role of $L_{\max}$. \hfill$\square$

\paragraph{Corollary (Stability vs Linear Weighted Loss).}
Compared with $\mathcal{L}_{\mathrm{plain}} = \lambda L_{\mathrm{MAE}} + L_{\mathrm{CE}}$, MMTG-Loss:
\begin{enumerate}
    \item Is less sensitive to loss scale changes,
    \item Avoids static hyperparameter dominance,
    \item Produces smoother gradient trajectories,
    \item does not introduce a negative coefficient on the smaller loss term,
    \item Encourages more balanced multitask convergence.
\end{enumerate}

\subsection{Multi-Configuration Ranking Evaluation Based on Spearman's $\rho$}
\begin{figure*}[t]
\centering
\vspace{-6pt}
\includegraphics[width=180mm]{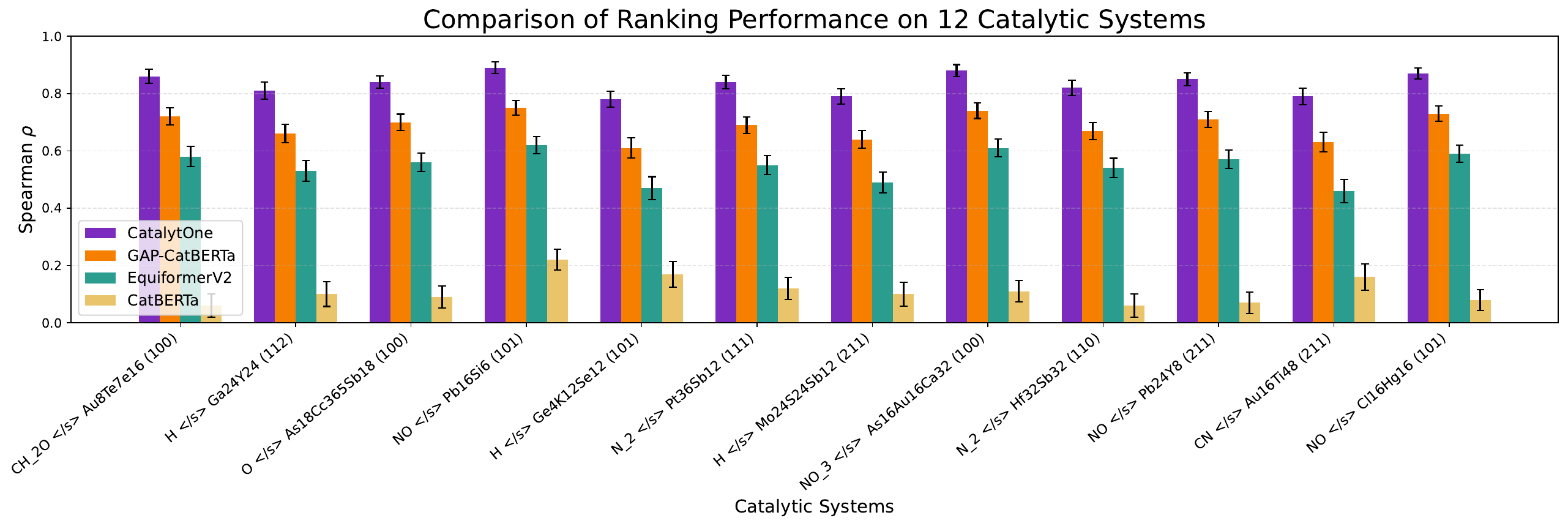}
\caption{Comparison of intra-system ranking performance on 12 catalytic systems using Spearman's $\rho$. For each catalytic system, four methods, including CatalytOne, GAP-CatBERTa, EquiformerV2, and CatBERTa, are compared in terms of their ability to rank multiple configurations according to the predicted relaxed energy. A higher Spearman's $\rho$ indicates better consistency between the predicted ranking and the ground-truth ranking. Each bar represents the average result over five repeated experiments, and the error bars denote the corresponding variation. CatalytOne consistently achieves the highest Spearman's $\rho$ across all 12 systems, demonstrating superior ranking accuracy and stability in multi-configuration screening tasks.}
\label{fig:spearman_rho_ranking}
\end{figure*}

To quantitatively evaluate the ability of the model to distinguish the stability of different configurations within the same catalytic system, we introduce the intra-system ranking metric Spearman's rank correlation coefficient (Spearman's $\rho$), which is defined as
\begin{equation}
\rho = 1 - \frac{6\sum_{i=1}^{n} d_i^2}{n(n^2-1)},
\end{equation}
where $n$ denotes the number of configurations in the same catalytic system, and $d_i$ represents the rank difference of the $i$-th configuration between the ground-truth ranking and the predicted ranking. The value of Spearman's $\rho$ ranges from $[-1,1]$, and a value closer to 1 indicates better ranking performance. The results are shown in Fig.~\ref{fig:spearman_rho_ranking}.

Specifically, we select 12 catalytic systems, each containing multiple different configurations, and use CatalytOne, GAP-CatBERTa, CatBERTa, and EquiformerV2 to predict the adsorption energyof each configuration, followed by intra-system ranking based on the predicted energies. Since a lower adsorption energyindicates a more stable configuration, we rank the predicted results in ascending order. Better ranking performance corresponds to a higher Spearman's $\rho$, indicating that the model is more capable of recovering the true stability order. To reduce the influence of randomness, each system is evaluated over five repeated experiments, and the mean results together with the error ranges are reported.

As shown in Fig.~\ref{fig:spearman_rho_ranking}, CatalytOne achieves the highest average Spearman's $\rho$ across all 12 catalytic systems, demonstrating the best overall performance. Moreover, the error bars of CatalytOne are generally smaller, indicating that its ranking capability is not only stronger but also more stable.

\section{Ablation study on three training variants and the dual-head output}

\begin{wrapfigure}{r}{0.48\textwidth}
    \centering
    \vspace{-0.2cm}
    \includegraphics[width=0.48\textwidth]{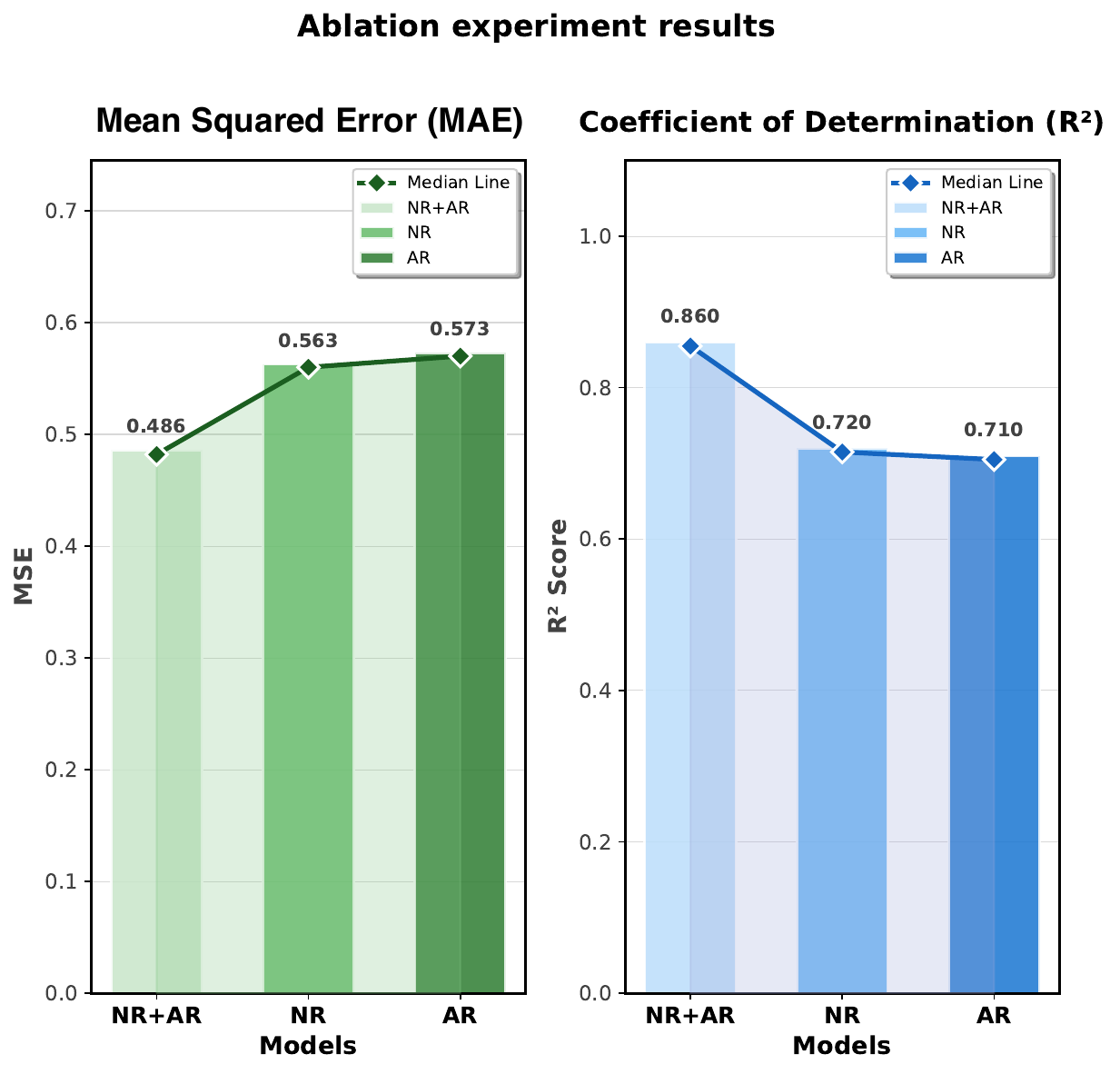}
    \vspace{-0.2cm}
    \caption{Ablation results for different output-head designs. The horizontal axis enumerates model variants (regression-only head, autoregressive-only head, and dual-head), and the vertical axis reports MAE and $R^2$. The dual-head design achieves slightly better performance on both metrics than either single-head variant, indicating that combining numerical regression with autoregressive generation benefits overall prediction performance.}
    \label{fig_ablation}
    \vspace{-0.3cm}
\end{wrapfigure}

The final CatalytOne output layer adopts a dual-head design: a numerical regression head and an autoregressive head. Both operate on the shared multimodal latent representation, performing regression and generation, respectively; the final prediction is taken as the average of the two outputs. To test the effectiveness of this design, we conduct ablation experiments with the following three training variants\cite{ab1} (results are shown in \cref{fig_ablation}):
\begin{enumerate}
    \item \textbf{Regression head only:} We remove the autoregressive head and retain only the numerical regression head to directly regress energies. This setting corresponds to the classical ``encoder--regressor'' architecture.
    \item \textbf{Autoregressive head only:} We remove the numerical regression head and retain only the autoregressive head, predicting energies by generating energy-related tokens and parsing them into numerical values.
    \item \textbf{Dual-head output (ours):} We keep both the numerical regression head and the autoregressive head, jointly optimize the two losses during training, and average the two head outputs as the final prediction during inference.
\end{enumerate}

Experimental results show that on OC20 and OC20-Dense, the dual-head design achieves slightly better MAE and $R^2$ than either single-head variant. Concretely, the regression-only model converges faster and is more stable, but exhibits limited extrapolation ability on certain complex systems. The autoregressive-only model is more strongly constrained by language priors during generation and tends to be slightly conservative when predicting extreme energy values. By simultaneously leveraging continuous regression signals and discrete generation signals, the dual-head structure provides complementary supervision and a regularization effect to some extent, resulting in improved overall performance.

\subsection{Latent space and separability of multiple configurations within the same system}

During pretraining, we align the three-dimensional geometric features extracted by EquiformerV2 with the corresponding textual features through contrastive learning, mapping both modalities into a shared latent space. After multimodal training, the model is able to perform inference within this shared representation space even under text-only inputs. The overall quality of cross-modal alignment is illustrated in Figure. \ref{hamap}, which demonstrates strong sample-level consistency between geometric and textual embeddings. Building upon this aligned latent space, we further investigate the model’s ability to discriminate between multiple adsorption configurations within the same adsorbate--catalyst system.

\begin{figure*}[t]
\centering
\vspace{-6pt}
\includegraphics[width=166mm]{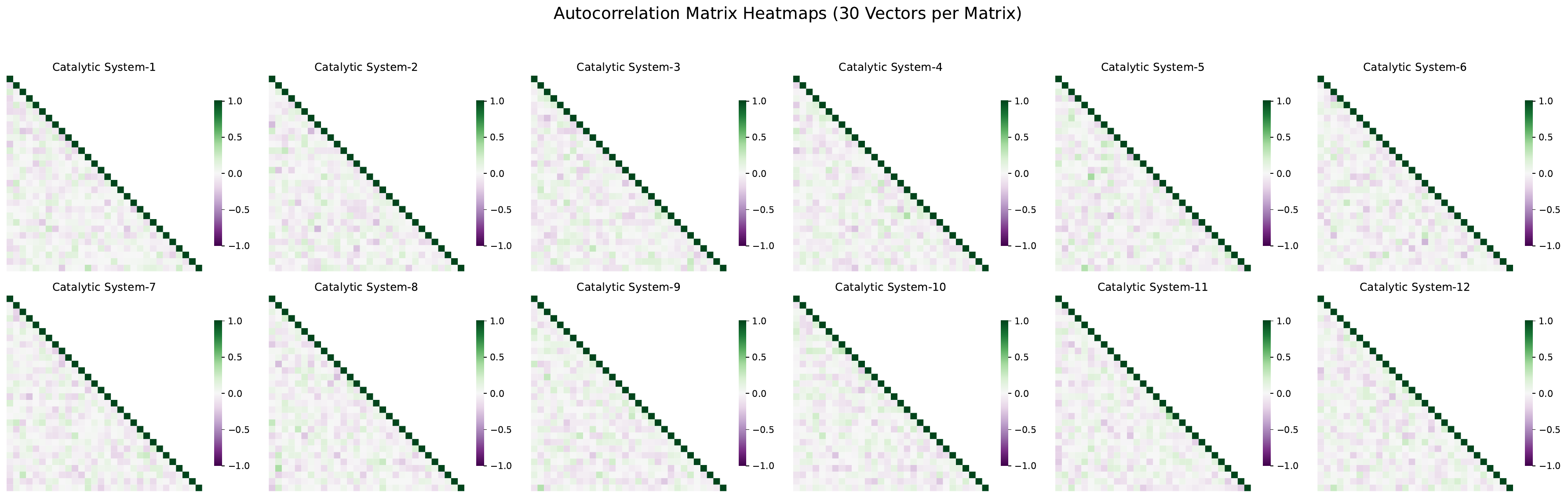}
\caption{
An example of autocorrelation similarity heatmaps for multi-configuration samples under the same catalytic system. Each subfigure corresponds to a fixed adsorbate--catalyst pair; the horizontal and vertical axes index different configurations, and the color denotes cosine similarity of CatalytOne latent embeddings. It can be observed that even within the same system, the representation similarity between different configurations is substantially separated, indicating that the model can discriminate local geometric differences rather than collapsing ``all configurations of the same system'' into nearly identical representations.
}
\label{fig_a7}
\end{figure*}

To evaluate CatalytOne’s discriminability in the ``same-system, multi-configuration'' setting, we select 12 catalytic systems from the dataset, each containing multiple adsorption configurations, with the smallest system comprising 31 configurations. For each system, we randomly sample 30 configurations and compute pairwise cosine similarities among their latent embeddings, forming autocorrelation similarity matrices that are visualized as heatmaps (see Figure~\ref{fig_a7}).

The results indicate that latent representations of different configurations within the same system neither collapse into uniformly high similarity (i.e., ``all configurations appear identical'') nor exhibit unstructured random dispersion. Instead, they form structured similarity patterns that evolve smoothly with geometric configuration changes. This suggests that CatalytOne effectively encodes configuration-level geometric differences while preserving system-level semantic coherence, thereby providing a robust representational foundation for distinguishing near-degenerate adsorption configurations and accurately predicting subtle energy variations.

\section{Cross-modal Alignment Analysis }

To quantitatively evaluate the cross-modal alignment quality between geometric and textual modalities in CatalytOne, we present Figure~\ref{hamap} in the appendix to visualize the similarity relationships between graph embeddings and text embeddings learned by the model.

Figure \ref{hamap} shows the cosine similarity matrix between molecular geometric embeddings and textual embeddings, where the horizontal and vertical axes correspond to sample indices, and the color encodes similarity scores in the shared latent space. Prior to cross-modal alignment training, the similarity matrix exhibits a largely uniform and unstructured distribution, indicating weak correspondence between geometric and textual representations. After introducing contrastive learning for multimodal alignment, a clear diagonal structure emerges in the similarity matrix, suggesting that representations of the same adsorption configuration in graph and text spaces are successfully brought closer, while similarities between different samples are substantially reduced.

The primary objective of this experiment is to verify whether CatalytOne can construct a unified cross-modal latent space in which three-dimensional geometric features and textual semantic features achieve sample-level semantic correspondence. This alignment capability is not only a fundamental prerequisite for joint graph--text reasoning, but also a key mechanism that enables the model to retain geometric sensitivity even under text-only input settings.

\begin{figure*}[htp]
\centering
\includegraphics[width=166mm]{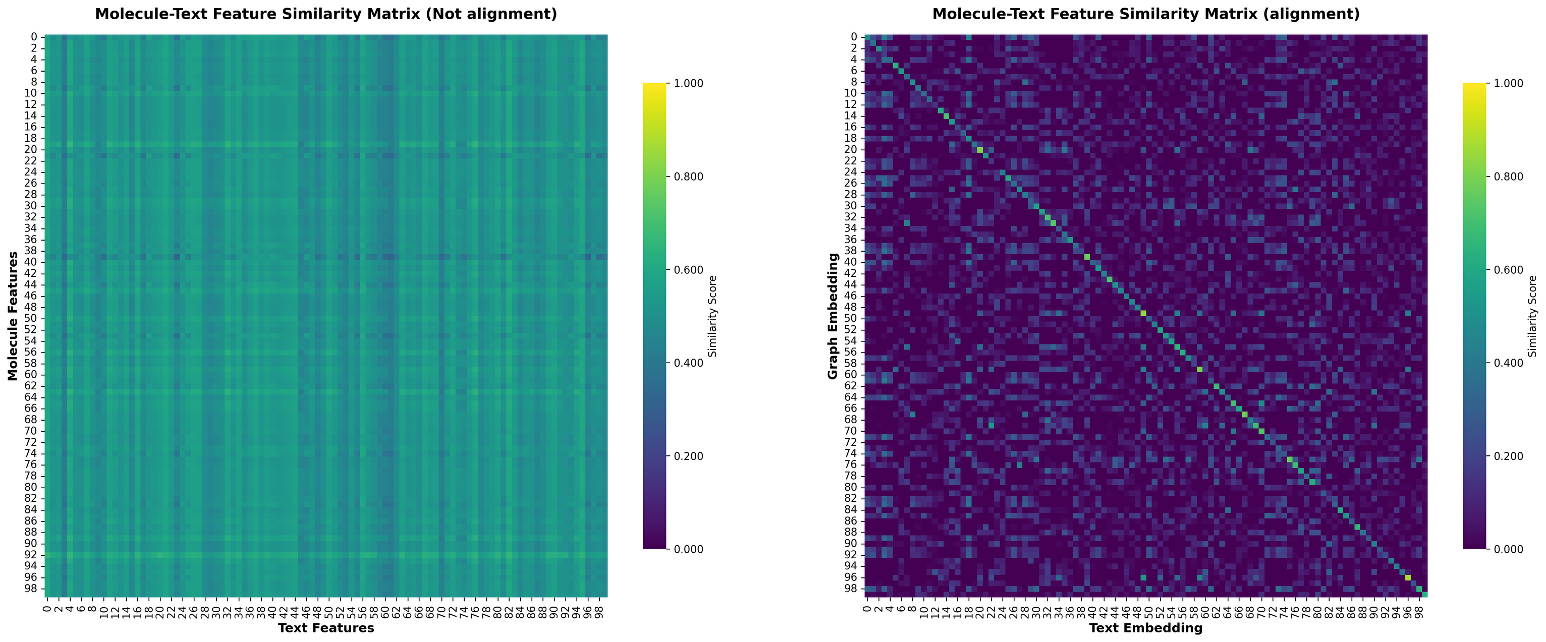}
\caption{
Illustration of cross-modal alignment. The figure shows a similarity matrix between geometric embeddings and text embeddings, with the horizontal and vertical axes corresponding to sample indices. After multimodal alignment, a clear diagonal structure emerges in the similarity matrix, indicating that the geometric and textual representations of the same configuration are highly consistent in the latent space, whereas similarities between different configurations are substantially lower.
}
\label{hamap}
\end{figure*}

\subsection{Impact of Training Data Scale on Model Performance}
\begin{wrapfigure}{r}{0.48\textwidth}
    \centering
    \vspace{-0.2cm}
    \includegraphics[width=0.48\textwidth]{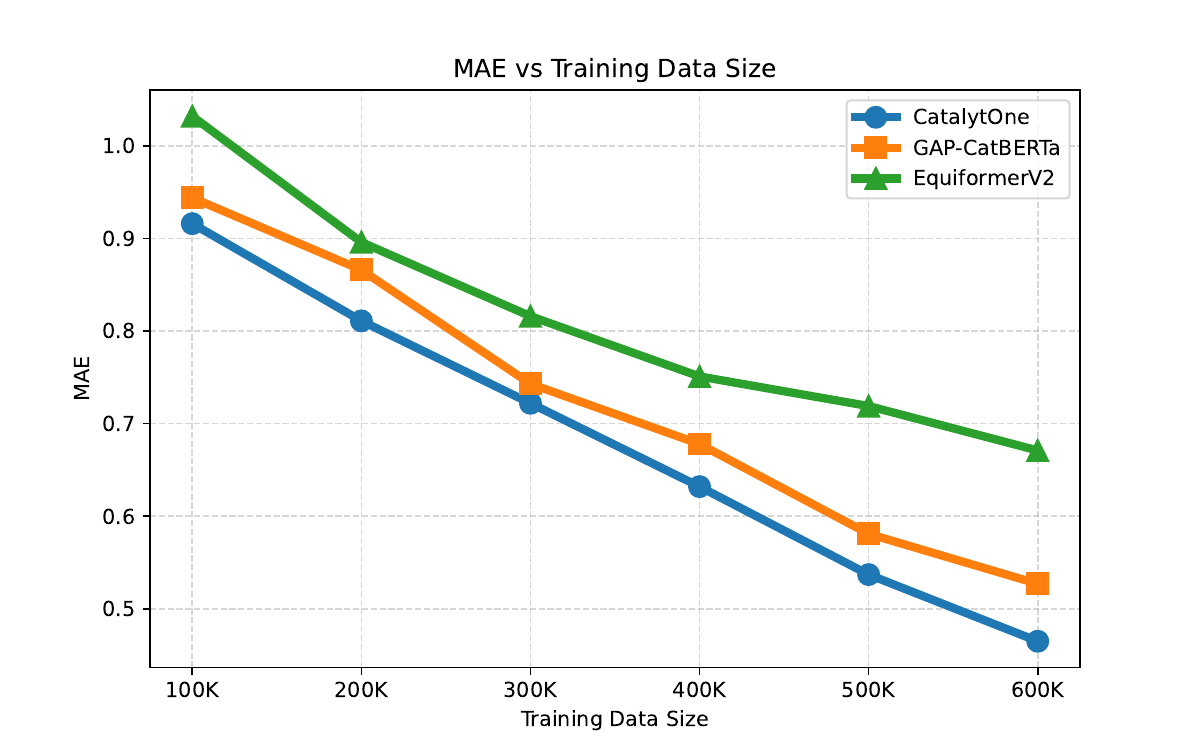}
    \vspace{-0.2cm}
    \caption{Plot of performance versus training data size.}
    \label{fig:mae_vs_data_size}
    \vspace{-0.3cm}
\end{wrapfigure}

To further analyze the performance variation of different models under continuously increasing training data scale, we plot the MAE curves of three methods under different training set sizes, as shown in Fig.~\ref{fig:mae_vs_data_size}. The horizontal axis represents the training data scale, namely $50\mathrm{K}$, $100\mathrm{K}$, $150\mathrm{K}$, $200\mathrm{K}$, $250\mathrm{K}$, $300\mathrm{K}$, and $340\mathrm{K}$, while the vertical axis denotes the mean absolute error (MAE). The compared models include CatalytOne, GAP-CatBERTa, and Equiformer-V2.

From the overall trend, the MAE values of all three methods decrease as the training data scale increases, indicating that enlarging the training dataset can effectively improve prediction accuracy. This observation suggests that all three models benefit from larger-scale data, and that training data expansion has general significance for improving the generalization ability in catalytic property prediction tasks.

However, judging from the magnitude of decline and the shapes of the curves, the three methods exhibit significant differences in their responses to increasing data scale. First, CatalytOne demonstrates the most pronounced performance improvement throughout the entire data expansion process. Its MAE continuously decreases with the increase of training data, and the slope of decline is consistently steeper than that of GAP-CatBERTa and Equiformer-V2. In particular, when the data scale continues to expand in the middle and later stages, CatalytOne still maintains a clear downward trend without showing an obvious performance plateau. This indicates that CatalytOne has stronger data utilization capability and can continuously learn useful information from newly added samples, thereby further improving prediction performance.

In contrast, although GAP-CatBERTa also shows a stable decline as the training data increases, its overall reduction is smaller than that of CatalytOne, and its curve slope is relatively gentler. This suggests that while the method can also benefit from a larger training set, its performance gain is less sensitive to data scale expansion, meaning that its ability to further exploit the value of newly added data is inferior to that of CatalytOne.

The trend of Equiformer-V2 exhibits another characteristic. Its MAE decreases rapidly from small-scale to medium-scale data, indicating that the model can quickly learn effective representations in the early stage of training. However, as the data size continues to grow, the performance improvement gradually diminishes, and the later part of the curve becomes noticeably flatter, showing a certain plateau effect. This implies that under the current task setting, the benefit of Equiformer-V2 from large-scale data expansion is diminishing. Its model capacity, representation mechanism, or optimization strategy may already be approaching the performance limit under the current architecture, and thus the marginal gain brought by simply increasing the number of training samples becomes limited.

A further comparison among the three curves shows that CatalytOne consistently outperforms the other two methods across the entire range of training data scales, and its advantage becomes more pronounced under larger-scale data conditions. In particular, while Equiformer-V2 gradually approaches a flat trend, CatalytOne still maintains a strong downward trajectory. This phenomenon is of considerable importance, as it indicates that CatalytOne not only achieves the best results within the current experimental range, but also retains the potential to further reduce prediction error under even larger training data scales. In other words, compared with the baseline methods, CatalytOne demonstrates superior scalability and greater room for further performance improvement.

A possible reason for this phenomenon is that CatalytOne is more effective in feature modeling and information extraction, enabling it to make fuller use of the statistical advantages brought by data scale expansion. As the number of training samples increases, the model is able to better learn the complex correlation patterns within catalytic systems, thereby continuing to benefit in larger data regimes. By contrast, the baseline methods, especially Equiformer-V2, show a noticeable narrowing of performance gains once the data scale reaches a certain level, indicating that their efficiency in absorbing newly added samples gradually declines.

\section{{Ablation Study of Cross-Modal Contrastive Alignment}}
\label{sec:alignment_ablation}

{To evaluate the effectiveness of cross-modal contrastive
alignment, we remove Phase 1 from the training pipeline
of CatalytOne and directly initiate training from Phase 2,
without performing contrastive alignment between 3D
structural features and textual features. We then compare
the adsorption-energy prediction performance under the
two settings.}

\begin{table}[htbp]
    \centering
    \caption{Ablation results of cross-modal contrastive alignment.}
    \label{tab:alignment_ablation}
    \begin{tabular}{lc}
        \toprule
        Model & MAE (eV) $\downarrow$ \\
        \midrule
        CatalytOne (w/o Phase 1) & 0.474 \\
        CatalytOne (w/ Phase 1)  & \textbf{0.427} \\
        \bottomrule
    \end{tabular}
\end{table}

{As shown in Table~\ref{tab:alignment_ablation}, removing
Phase 1 increases the MAE from 0.427 eV to 0.474 eV.
Compared with the variant without alignment, incorporating
cross-modal contrastive alignment reduces the MAE by
approximately 9.9\%. These results suggest that performing
cross-modal contrastive alignment prior to joint training
facilitates the association between 3D geometric features
and textual semantic features, providing a more effective
representation foundation for subsequent cross-modal fusion
and thereby improving adsorption-energy prediction accuracy.}

\section{Training pipeline for Step-1}
\label{Training pipeline}
\subsection{Overall design}

CatalytOne is trained using a three-stage pipeline that follows the organizational form of Qwen2.5-VL\cite{yang2024qwen25} while being customized to the multimodal characteristics of catalytic systems (text + 3D atomistic graphs). The overall objective is to enable the large language model, while preserving $SE(3)$/$E(3)$-equivariant geometric information, to: (i) jointly represent and leverage complementary information from text and 3D graphs for energy regression; (ii) perform robust inference when a sub-modality is missing; and (iii) execute bidirectional, instruction-following generation and inverse design between ``energy'' and ``structure strings/CIF.''

Notationally, we denote the model trained multimodally but using only text inputs at inference as CatalytOne*, and the full model that uses both graph and text inputs at inference as CatalytOne.

\subsection{Stage 1: graph--text alignment pretraining}

In the initial pretraining stage, CatalytOne primarily trains the 3D structural feature encoder (the EquiformerV2 branch) and the fully connected projection layer, while keeping the LLM parameters frozen. Using approximately 100k paired 3D-structure--configuration-text samples, the model aligns the 3D molecular features extracted by EquiformerV2 with the corresponding text embeddings via cross-modal contrastive learning, thereby establishing graph--text consistency in the latent space. The goal of this stage is to ensure that the model can stably capture key geometric information from 3D structures and establish one-to-one correspondence with textual descriptions, laying the foundation for subsequent joint pretraining and downstream tasks.

\subsection{Stage 2: multimodal joint pretraining}

In Stage~2, we unfreeze all parameters (including the LLM) based on the Stage~1 initialization, and scale up to a larger pretraining dataset. Compared with Stage~1, this stage introduces an additional $\sim$240k multimodal samples, covering a broader range of adsorbate--catalyst combinations and configuration diversity. Relative to the subset used in Stage~1, the Stage~2 dataset includes and extends earlier samples, thereby improving the model's ability to capture more complex geometric patterns and semantic conditions while maintaining graph--text alignment.

The training objective in this stage is to fully exploit complex interactions between 3D molecular structures and textual information within a unified multimodal backbone, such that the model can not only predict relaxed energies accurately when geometric information is available, but also fall back to reasonable performance when some modalities are missing. Through joint pretraining across diverse adsorption systems, CatalytOne acquires a more comprehensive representation capacity for the intricate relationships between 3D structures and text.

\subsection{Stage 3: instruction fine-tuning}

In the instruction fine-tuning stage, CatalytOne freezes the parameters of EquiformerV2 and the projection layer, and fine-tunes only the LLM component. We construct an instruction dataset of approximately 25k instances, including multimodal dialogue data and text-only dialogue data, covering multiple instruction types in a question--answer format, such as energy prediction and inverse generation. This multi-faceted data construction enables the model to learn to understand and execute natural-language instructions under different modality combinations (graph+text, text-only, etc.), thereby exhibiting stronger adaptability and robustness in real-world scenarios with missing modalities and diverse conditions.

\subsection{Analysis of Models Scale and Potential}
\begin{wraptable}{r}{0.76\textwidth}
\vspace{-10pt}
\centering
\caption{Comparison of model size, relative training compute, and relative inference cost.}
\label{tab:model_efficiency}
\begin{tabular}{lccc}
\hline
Model & Parameters & Relative training compute & Relative inference cost \\
\hline
SchNet        & 7.4M         & 1.0$\times$      & 1.0$\times$ \\
DimeNet++     & 3.5M         & 1.5--2.5$\times$ & 1.5--2.0$\times$ \\
PaiNN         & 13M          & 1.3--2.0$\times$ & 1.2--1.8$\times$ \\
Equiformer    & 3.53M        & 2.0--3.5$\times$ & 1.8--3.0$\times$ \\
GemNet-OC     & 41M          & 3.0--5.0$\times$ & 2.5--4.0$\times$ \\
EquiformerV2  & 153M         & 4.0--7.0$\times$ & 3.0--5.0$\times$ \\
CatBERTa      & 125M         & 1.2--1.8$\times$ & 1.1--1.5$\times$ \\
CatalytOne  & $\sim$3.153B & 20--40$\times$   & 15--30$\times$ \\
GAP-CatBERTa  & $\sim$145M+7B & 35--70$\times$  & 30--60$\times$ \\
\hline
\end{tabular}
\vspace{-10pt}
\end{wraptable}
As shown in Table~\ref{tab:model_efficiency}, different models exhibit significant differences in parameter scale, training compute, and inference cost. SchNet, DimeNet++, PaiNN, Equiformer, GemNet-OC, EquiformerV2, and CatBERTa are generally task-specific predictive models with relatively manageable parameter sizes and comparatively lower training and inference overhead. In contrast, CatalytOne has approximately 3.153B parameters, with training compute reaching 20--40 times that of the baseline model and inference cost reaching 15--30 times, making it clearly a large-scale model. Therefore, if evaluated solely from the perspective of computational efficiency for property prediction tasks, CatalytOne does not hold an advantage.

However, Table~\ref{tab:model_efficiency} reflects not only differences in computational cost, but also differences in model capability and positioning. Most of the aforementioned models are primarily designed for single-task property prediction, whereas the goal of CatalytOne extends beyond property prediction. Instead, it is designed as a unified foundation model for catalytic materials, integrating 3D structural understanding, property prediction, inverse design, and multimodal knowledge interaction into a single framework. Although it has a larger parameter scale and lower inference efficiency, such a model possesses stronger generality and greater extensibility, and therefore should not be evaluated solely in terms of computational cost.

According to the current results, CatalytOne has already demonstrated preliminary inverse design capability, indicating that it is no longer merely a conventional property prediction model, but is instead evolving toward a multimodal foundation model for catalytic materials. In the future, the CatalytOne architecture can be further extended to support a broader range of tasks, including but not limited to property prediction, inverse design, and multimodal knowledge question answering. Therefore, although CatalytOne incurs the highest computational cost among the models listed in Table~\ref{tab:model_efficiency}, its research value and future potential as a vision-language multimodal foundation model for catalytic materials are equally worthy of attention.

\subsection{Effect of Different Models on the Results}

To analyze the influence of different model combinations on relaxed adsorption energy prediction, we compare text-only models, 3D-structure-only models, and multimodal fusion models. The results are summarized in Table~\ref{tab:model_ablation}. Overall, models using only textual information or only 3D structural information show relatively higher prediction errors, whereas combining a large language model with a graph neural network consistently reduces the MAE. This indicates that textual semantic information and 3D geometric information are complementary for this task.

The overall trend shows that multimodal fusion models outperform single-modality models. For example, Equiformer-V2 + Qwen2.5 achieves an MAE of $0.486 \pm 0.018$, which is lower than using Qwen2.5 or Equiformer-V2 alone. Similarly, SchNet + Qwen2.5 also performs substantially better than SchNet alone. These results demonstrate that the ``LLM + GNN'' paradigm can more effectively exploit both structural and textual information in catalytic systems, leading to improved prediction accuracy.

Further comparison among different fusion settings shows that stronger 3D structural encoders and stronger language models generally lead to better performance. Equiformer-V2 + Qwen2.5 outperforms both SchNet + Qwen2.5 and Equiformer-V2 + LLaMA, suggesting that both geometric feature extraction and textual understanding are important for the final prediction performance.

\begin{wraptable}{r}{0.48\textwidth}
\centering
\caption{Effect of different model combinations on relaxed adsorption energy prediction.}
\label{tab:model_ablation}
\resizebox{0.48\textwidth}{!}{
\begin{tabular}{lc}
\toprule
Model & MAE \\
\midrule
Equiformer-V2 + Qwen2.5 & $0.447 \pm 0.017$ \\
Qwen2.5 & $0.614 \pm 0.018$ \\
Equiformer-V2 & $0.625 \pm 0.014$ \\
SchNet + LLaMA & $0.511 \pm 0.034$ \\
LLaMA & $0.635 \pm 0.025$ \\
SchNet & $0.988 \pm 0.012$ \\
SchNet + Qwen2.5 & $0.486 \pm 0.046$ \\
Equiformer-V2 + LLaMA & $0.507 \pm 0.029$ \\
\bottomrule
\end{tabular}
}
\end{wraptable}
In summary, the effect of different models is mainly reflected in two aspects: single-modality models have limited predictive capability, while multimodal fusion significantly reduces the prediction error; meanwhile, the performance of the fusion model depends on the capability of both the structural encoder and the language model. Among all compared models, Equiformer-V2 + Qwen2.5 achieves the lowest MAE, indicating that this combination most effectively captures the structure--semantics relationship in catalytic adsorption systems.

\section{Detailed Definitions of the Stage-II Reward Function}
\label{grpo_loss}

This appendix provides the detailed definitions of the four reward terms introduced
in Section~\ref{sec:grpo}. The composite structural-quality reward is defined as
\begin{equation}
\begin{aligned}
R(x,y)={}&
0.60R_{\mathrm{comp}}(x,y)
+0.20R_{\mathrm{parse}}(y)\\
&+0.10R_{\mathrm{valid}}(y)
+0.10R_{\mathrm{phys}}(y).
\end{aligned}
\label{eq:app_total_reward}
\end{equation}

The four components evaluate compositional consistency, CIF parseability,
structural validity, and physical plausibility, respectively.

\subsection{Atomic Composition Matching Reward}
\label{app:composition_reward}

The atomic composition matching reward constrains the element types and atom
counts of the generated CIF to match the target composition specified in the input
prompt.

Let the target composition be
\begin{equation}
    \mathbf{c}^{*}
    =
    \left\{
    (e,n^{*}_{e}) \mid e\in\mathcal{E}^{*}
    \right\},
\end{equation}
where $\mathcal{E}^{*}$ denotes the target element set and $n^{*}_{e}$ is the
expected number of atoms of element $e$. The composition parsed from the generated
CIF is
\begin{equation}
    \mathbf{c}
    =
    \left\{
    (e,n_e) \mid e\in\mathcal{E}
    \right\}.
\end{equation}

The missing-element and extra-element sets are defined as
\begin{equation}
    \mathcal{M}=\mathcal{E}^{*}\setminus\mathcal{E},
    \qquad
    \mathcal{X}=\mathcal{E}\setminus\mathcal{E}^{*}.
\end{equation}

If one or more target elements are missing, the reward is
\begin{equation}
    R_{\mathrm{comp}}
    =
    \max\left(-15,-8-2|\mathcal{M}|\right),
    \qquad |\mathcal{M}|>0.
\label{eq:missing_element_reward}
\end{equation}

If no target element is missing but extra elements are present, the reward is
\begin{equation}
    R_{\mathrm{comp}}
    =
    \max\left(-15,-5-2|\mathcal{X}|\right),
    \qquad
    |\mathcal{M}|=0,\ |\mathcal{X}|>0.
\label{eq:extra_element_reward}
\end{equation}

When the element sets match exactly, i.e.,
$\mathcal{E}=\mathcal{E}^{*}$, the mean relative atom-count error is computed as
\begin{equation}
    \bar{\epsilon}
    =
    \frac{1}{|\mathcal{E}^{*}|}
    \sum_{e\in\mathcal{E}^{*}}
    \frac{|n_e-n^{*}_{e}|}{n^{*}_{e}}.
\label{eq:mean_count_error}
\end{equation}

The corresponding composition reward is
\begin{equation}
R_{\mathrm{comp}}
=
\begin{cases}
    10,  & \bar{\epsilon}=0,\\
    8,   & 0<\bar{\epsilon}<0.05,\\
    5,   & 0.05\leq\bar{\epsilon}<0.10,\\
    2,   & 0.10\leq\bar{\epsilon}<0.20,\\
    -2,  & 0.20\leq\bar{\epsilon}<0.30,\\
    -5,  & 0.30\leq\bar{\epsilon}<0.50,\\
    -10, & \bar{\epsilon}\geq0.50.
\end{cases}
\label{eq:app_composition_reward}
\end{equation}

This term is assigned the largest weight because an otherwise valid CIF does not
represent the intended material system when its elemental composition is incorrect.

\subsection{CIF Parseability Reward}
\label{app:parse_reward}

The parseability reward determines whether the generated text can be converted into
a structure object by a standard CIF parser. Let
\begin{equation}
    s=\operatorname{Parse}(y)
\end{equation}
denote the CIF parsing operation. The reward is defined as
\begin{equation}
R_{\mathrm{parse}}(y)
=
\begin{cases}
    10,  & \text{if $y$ can be successfully parsed},\\
    -20, & \text{otherwise}.
\end{cases}
\label{eq:app_parse_reward}
\end{equation}

This reward suppresses outputs that superficially resemble CIF files but cannot be
processed by crystal-structure analysis software. When parsing fails, the generated
text is not considered suitable for subsequent structure-based validity and
plausibility checks.

\subsection{Structural Validity Reward}
\label{app:valid_reward}

The structural validity reward evaluates whether the parsed structure has a
reasonable unit cell, atom count, fractional-coordinate range, and density. It is
defined as
\begin{equation}
    R_{\mathrm{valid}}
    =
    \max\left(-10,10-P_{\mathrm{valid}}\right),
\label{eq:app_valid_reward}
\end{equation}
where
\begin{equation}
    P_{\mathrm{valid}}
    =
    P_{\mathrm{vol}}
    +P_{\mathrm{atom}}
    +P_{\mathrm{coord}}
    +P_{\mathrm{density}}.
\label{eq:valid_penalty}
\end{equation}

\paragraph{Unit-cell volume penalty.}
Let $V$ denote the unit-cell volume. The volume penalty is
\begin{equation}
P_{\mathrm{vol}}
=
\begin{cases}
    3, & V<1.0\ \text{or}\ V>100000.0,\\
    0, & \text{otherwise}.
\end{cases}
\label{eq:volume_penalty}
\end{equation}

\paragraph{Atom-count penalty.}
Let $N$ denote the total number of atoms in the generated structure. The atom-count
penalty is
\begin{equation}
P_{\mathrm{atom}}
=
\begin{cases}
    10, & N<1,\\
    2,  & N>1000,\\
    0,  & \text{otherwise}.
\end{cases}
\label{eq:atom_count_penalty}
\end{equation}

\paragraph{Fractional-coordinate penalty.}
Let the fractional coordinates of atom $i$ be
\begin{equation}
    \mathbf{f}_i=(f_{i1},f_{i2},f_{i3}).
\end{equation}
Considering periodic boundary conditions and numerical errors, each coordinate
component is allowed to lie within $[-0.1,1.1]$. The number of atoms containing
at least one coordinate component outside this interval is
\begin{equation}
N_{\mathrm{bad}}
=
\sum_{i=1}^{N}
\mathbb{I}
\left[
\exists j\in\{1,2,3\}:
f_{ij}<-0.1\ \text{or}\ f_{ij}>1.1
\right],
\label{eq:bad_coordinate_count}
\end{equation}
where $\mathbb{I}[\cdot]$ denotes the indicator function. The coordinate penalty is
\begin{equation}
    P_{\mathrm{coord}}
    =
    \min\left(3,0.5N_{\mathrm{bad}}\right).
\label{eq:coordinate_penalty}
\end{equation}

\paragraph{Density penalty.}
Let $\rho$ denote the density of the generated structure. The density penalty is
\begin{equation}
P_{\mathrm{density}}
=
\begin{cases}
    2, & \rho<0.1\ \text{or}\ \rho>30.0,\\
    0, & \text{otherwise}.
\end{cases}
\label{eq:density_penalty}
\end{equation}

Combining the above terms gives
\begin{equation}
\begin{aligned}
R_{\mathrm{valid}}
=
\max\bigl(
    -10,\,
    10
    -P_{\mathrm{vol}}
    -P_{\mathrm{atom}}
    -P_{\mathrm{coord}}
    -P_{\mathrm{density}}
\bigr).
\end{aligned}
\label{eq:app_valid_reward_expanded}
\end{equation}

\subsection{Physical Plausibility Reward}
\label{app:physical_reward}

The physical plausibility reward evaluates whether the spatial arrangement of atoms
violates basic geometric and physical constraints. It is defined as
\begin{equation}
    R_{\mathrm{phys}}
    =
    \max\left(-10,10-P_{\mathrm{phys}}\right),
\end{equation}
where
\begin{equation}
    P_{\mathrm{phys}}
    =
    P_{\mathrm{dist}}+P_{\mathrm{vpa}}.
\end{equation}

\paragraph{Minimum interatomic-distance penalty.}
Let $d_{ij}$ denote the distance between atoms $i$ and $j$. The minimum
interatomic distance is
\begin{equation}
    d_{\min}
    =
    \min_{i\neq j}d_{ij}.
\label{eq:min_distance}
\end{equation}
The corresponding penalty is
\begin{equation}
P_{\mathrm{dist}}
=
\begin{cases}
    8, & d_{\min}<0.5\,\text{\AA},\\
    3, & 0.5\,\text{\AA}\leq d_{\min}<1.0\,\text{\AA},\\
    0, & d_{\min}\geq1.0\,\text{\AA}.
\end{cases}
\label{eq:distance_penalty}
\end{equation}

A minimum distance below $0.5\,\text{\AA}$ indicates severe atomic overlap,
whereas a value below $1.0\,\text{\AA}$ indicates that at least two atoms are
unreasonably close.

\paragraph{Volume-per-atom penalty.}
The volume per atom is defined as
\begin{equation}
    v_{\mathrm{atom}}=\frac{V}{N}.
\label{eq:volume_per_atom}
\end{equation}
The corresponding penalty is
\begin{equation}
P_{\mathrm{vpa}}
=
\begin{cases}
    4, & v_{\mathrm{atom}}<3.0,\\
    2, & v_{\mathrm{atom}}>150.0,\\
    0, & \text{otherwise}.
\end{cases}
\label{eq:vpa_penalty}
\end{equation}

A small volume per atom indicates an overcrowded structure, whereas an excessively
large value indicates an abnormally sparse structure. The final physical
plausibility reward is therefore
\begin{equation}
R_{\mathrm{phys}}
=
\max\left(
    -10,\,
    10-P_{\mathrm{dist}}-P_{\mathrm{vpa}}
\right).
\label{eq:app_physical_reward}
\end{equation}

\section{Implementation of the GRPO Objective}
\label{app:grpo_implementation}

The main text presents the sequence-level GRPO objective. In implementation, the
policy and reference-policy probabilities are normalized by sequence length to reduce
the influence of different CIF sequence lengths.

For a generated sequence $y=(y_1,\ldots,y_T)$, the length-normalized log
probability under the current policy is
\begin{equation}
    \ell_{\theta}(x,y)
    =
    \frac{1}{T}
    \sum_{t=1}^{T}
    \log
    \pi_{\theta}
    \left(
        y_t\mid x,y_{<t}
    \right),
\label{eq:app_policy_log_probability}
\end{equation}
and the corresponding reference-policy log probability is
\begin{equation}
    \ell_{\mathrm{ref}}(x,y)
    =
    \frac{1}{T}
    \sum_{t=1}^{T}
    \log
    \pi_{\mathrm{ref}}
    \left(
        y_t\mid x,y_{<t}
    \right).
\label{eq:app_reference_log_probability}
\end{equation}

The KL regularization term is estimated along the sampled trajectory as
\begin{equation}
\begin{aligned}
D_{\mathrm{KL}}(x,y)
=
\frac{1}{T}
\sum_{t=1}^{T}
\bigg[
    &\log\pi_{\theta}
    \left(y_t\mid x,y_{<t}\right)\\
    &-\log\pi_{\mathrm{ref}}
    \left(y_t\mid x,y_{<t}\right)
\bigg].
\end{aligned}
\label{eq:app_sampled_kl}
\end{equation}

For a candidate $y^{(k)}$ with group-relative advantage $A_k$, the corresponding
training loss is
\begin{equation}
\mathcal{L}_{k}
=
-A_k\ell_{\theta}\left(x,y^{(k)}\right)
+
\beta D_{\mathrm{KL}}\left(x,y^{(k)}\right).
\label{eq:app_candidate_loss}
\end{equation}

The loss for a group of $K$ candidates is
\begin{equation}
    \mathcal{L}_{\mathrm{group}}
    =
    \frac{1}{K}
    \sum_{k=1}^{K}
    \mathcal{L}_{k}.
\label{eq:app_group_loss}
\end{equation}

For each training prompt, the current policy first generates a group of candidate
CIFs. The four reward components are then evaluated and combined according to
Equation~\eqref{eq:app_total_reward}. The group rewards are normalized to obtain
the relative advantages, after which the policy parameters are updated by minimizing
Equation~\eqref{eq:app_group_loss}. The reference policy remains frozen throughout
this stage.
\section{Data Construction and Description}
\label{Data_OC20}
\subsection{Datasets: OC20 (460k) and OC20-Dense}
\label{subsec:datasets_oc20_oc20dense}

\paragraph{OC20 (IS2RE/IS2RS subset, 460k).}
Open Catalyst 2020 (OC20) is a large-scale benchmark dataset for heterogeneous catalysis and adsorption modeling, providing density functional theory (DFT) relaxation trajectories computed with the revised Perdew--Burke--Ernzerhof (RPBE) exchange--correlation functional~\cite{chanussot2021oc20}. OC20 covers a diverse set of adsorbates and catalytic surfaces, and defines several standard machine learning tasks, including initial-structure-to-adsorption adsorption prediction (IS2RE), initial-structure-to-relaxed-structure prediction (IS2RS), and structure-to-energy-and-force prediction (S2EF)~\cite{chanussot2021oc20}. Following the experimental setup in~\cite{ock2024multimodal}, we adopt the IS2RE/IS2RS subset of OC20, which contains 460,328 DFT relaxation trajectories (denoted as OC20 (460k)). Since our objective is to predict system stability based on relaxed adsorption configurations, we retain only the final converged structure from each relaxation trajectory and use the corresponding adsorption energyas the supervision label~\cite{ock2024multimodal}.

\paragraph{OC20-Dense.}
Although OC20 provides broad coverage of adsorbate types and catalytic surface compositions, its sampling of adsorption configurations for a given adsorbate--surface system remains relatively sparse, which limits its ability to support systematic modeling and search for the global minimum-energy configuration (i.e., adsorption energy)~\cite{lan2023adsorbml,ock2024multimodal}. To address this limitation, the AdsorbML project introduced the OC20-Dense dataset~\cite{lan2023adsorbml}, which generates high-density initial adsorption configurations using heuristic strategies and random initialization, followed by relaxation using machine learning (ML) interatomic potentials and DFT to obtain accurate structures and energy annotations~\cite{lan2023adsorbml,ock2024multimodal}. OC20-Dense contains approximately 1,000 unique adsorbate--surface pairs, drawn from the OC20 validation set and balanced across the in-domain split and three out-of-domain (OOD) splits, while ensuring no overlap with the OC20 training set to prevent train--test leakage.

In our experimental setup, we follow the dataset split defined in~\cite{ock2024multimodal}, where the OC20-Dense training subset contains 15,450 samples and is incorporated as auxiliary training data to enhance configurational diversity and generalization. The validation set is constructed by randomly sampling 9,001 systems from the OC20 OOD splits. For testing, we adopt the ML-valid structures released in the Open Catalyst Challenge 2023~\cite{ock2024multimodal,opencatalystchallenge2023}, which were generated by GemNet-OC, SCN, and eSCN models and evaluated using DFT single-point energy calculations. During test set construction, physically invalid configurations (e.g., failed adsorption, molecular dissociation, or excessive surface reconstruction) are removed. The final ML-relaxed test sets contain 11,508 (GemNet-OC), 11,630 (SCN), and 11,755 (eSCN) structures, among which 919, 922, and 922 configurations, respectively, have DFT-verified energies, enabling high-confidence evaluation on approximately 920 systems~\cite{ock2024multimodal}.

\subsection{Multimodal Dataset Construction for adsorption energyPrediction and Inverse Design}

\textbf{Motivation and Dataset Overview}

Most existing catalysis datasets (e.g., OC20 and OC20-Dense) primarily rely on single-modality structural representations, typically using 3D atomic coordinates or structured text encodings as model inputs, and therefore do not constitute truly multimodal supervised datasets. To support cross-modal structure--property learning and inverse materials design, we construct a multimodal conversational dataset that integrates textual semantic descriptions, 3D structural representations, and three-dimensional geometric information for adsorption energyprediction and energy-constrained inverse structure generation.

The dataset is derived from (i) a filtered OC20 subset (approximately 340k valid structures) and (ii) OC20-Dense (approximately 24k high-density configurational samples). For each structure, we construct three task-specific training instances, resulting in approximately 1.09 million multimodal conversational samples for multi-task training and cross-modal generalization evaluation.

\textbf{Data Sources and Sample Filtering}

\paragraph{OC20 Subset (460k $\rightarrow$ 340k).}

We select approximately 340,000 valid  structures from the OC20 IS2RE/IS2RS subset using the following criteria:

\begin{itemize}
    \item Successful DFT relaxation with valid adsorption energylabels;
    \item Removal of samples exhibiting failed adsorption, abnormal geometries, non-converged relaxations, or corrupted energy values;
    \item Retention of only the final converged configuration from each relaxation trajectory as the structural input.
\end{itemize}

\paragraph{OC20-Dense (24k).}

We incorporate approximately 24,000 high-density adsorption configurations to improve the model’s ability to distinguish near-degenerate configurations and identify global minimum-energy structures. All OC20-Dense samples undergo strict quality control and are verified to have no overlap with the OC20 training set.

\textbf{Task Formulation and Data Expansion Strategy}

For each three-dimensional structure, we construct \textbf{three complementary multimodal tasks}:

\begin{center}
\begin{tabular}{l c c}
\hline
Task Type & Samples per Structure & Objective \\
\hline
CIF Generation (\texttt{\_cif}) & 1 & Text $\rightarrow$ Structure \\
adsorption energyPrediction (\texttt{\_property}) & 1 & 3D Structure + Text $\rightarrow$ Energy \\
Energy-Conditioned Inverse Design (\texttt{\_design\_by\_energy}) & 1 & Energy $\rightarrow$ Structure \\
\hline
Total & 3 & --- \\
\hline
\end{tabular}
\end{center}

This task formulation unifies \textbf{forward structure--property prediction} (structure $\rightarrow$ property) and \textbf{inverse property--structure generation} (property $\rightarrow$ structure), thereby enhancing the model’s ability to perform materials discovery and energy-guided structural optimization.

\begin{figure}
  \centering
  \vspace{0pt}
  \includegraphics[width=\linewidth]{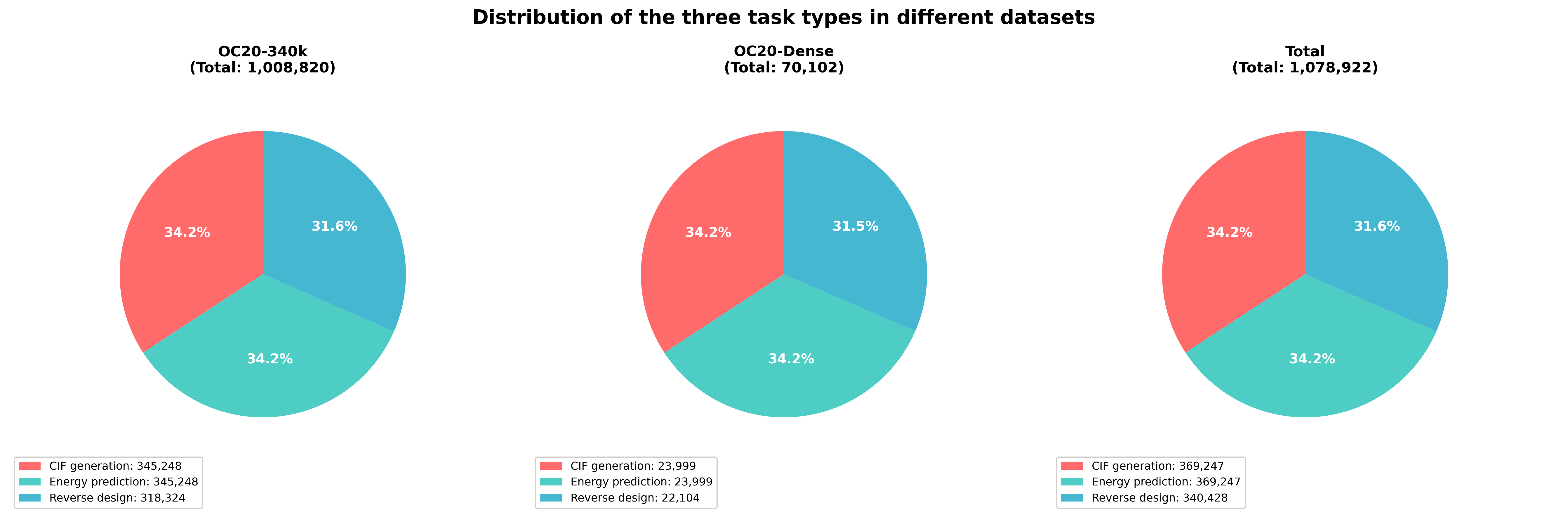}
  \caption{The diagram intuitively describes the distribution of the three tasks}
  \label{fig_data}
\end{figure}
\textbf{Task-wise Sample Statistics}
\label{subsec:taskwise_counts}

To quantify task coverage across data sources, we compute task-level statistics for both training datasets, as summarized in Table~\ref{tab:taskwise_counts} and Fig.~\ref{fig_data}.

\begin{table}[htbp]
  \centering
  \caption{Task-wise sample counts by data source}
  \label{tab:taskwise_counts}
  \begin{tabular}{lrrrr}
    \hline
    Data Source (Training File) & CIF Generation & adsorption energy & Inverse Design & Total \\
    \hline
    OC20 Subset (340k file) & 345{,}248 & 345{,}248 & 318{,}324 & 1{,}008{,}820 \\
    OC20-Dense (24k file) & 23{,}999  & 23{,}999  & 22{,}104  & 70{,}102 \\
    \hline
    Total (Both Training Sets) & 369{,}247 & 369{,}247 & 340{,}428 & 1{,}078{,}922 \\
    \hline
  \end{tabular}
\end{table}

We observe that the \texttt{\_cif} and \texttt{\_property} tasks follow a one-sample-per-system construction strategy, whereas the \texttt{\_design\_by\_energy} task is missing for a subset of systems (26,924 missing in the OC20 subset and 1,895 missing in OC20-Dense), primarily due to infeasible target energy constraints or unsatisfiable inverse design conditions.

\textbf{Task 1: CIF Generation (\texttt{\_cif})}

\textbf{Objective.}
Given a textual identifier of the system (adsorbate, surface, and Miller index), generate a valid CIF structure file, enabling text-to-structure generation.

\textbf{Input Modality.}
Text-only (no \texttt{<image>} token).

\textbf{Output Format.}
Standard CIF text containing lattice parameters, space group information, atomic species, and fractional coordinates.

\textbf{Input--Output Example.}

\begin{verbatim}
Input (human):
CHCH2OH</s>Ca8Ga16 (1 0 0) is the basic identification and chemical formula of a crystal material. Please generate the corresponding CIF (Crystallographic Information File) according to this information.

Output (gpt):
Ok, the CIF file I generated is as follows:
data_CHCH2OH</s>Ca8Ga16 (1 0 0)
loop_
_atom_type_symbol
_atom_type_electronegativity
_atom_type_radius
_atom_type_ionic_radius
Ca  1.000  1.800  1.140
Ga  1.810  1.300  0.760
H  2.200  0.250  0.000
C  2.550  0.700  0.300
O  3.440  0.600  1.260
_symmetry_space_group_name_H-M   P1
_cell_length_a   8.720
_cell_length_b   8.901
_cell_length_c   30.206
_cell_angle_alpha   90.000
_cell_angle_beta   90.000
_cell_angle_gamma   90.000
_symmetry_Int_Tables_number   1
_chemical_formula_structural   Ca8Ga16H4C2O
_chemical_formula_sum   'Ca8 Ga16 H4 C2 O1'
_cell_volume   2344.556
_cell_formula_units_Z   1
loop_ _symmetry_equiv_pos_site_id _symmetry_equiv_pos_as_xyz
1  'x, y, z'
loop_ 
_atom_site_type_symbol 
_atom_site_label _atom_site_symmetry_multiplicity _atom_site_fract_x 
_atom_site_fract_y _atom_site_fract_z
_atom_site_occupancy  
Ca  Ca0  1  0.042  0.000  0.479  1.0
Ca  Ca1  1  0.042  0.500  0.479  1.0
Ca  Ca2  1  0.282  0.994  0.594  1.0  
Ca  Ca3  1  0.339  0.506  0.601  1.0
...
\end{verbatim}

\textbf{Task 2: adsorption energyPrediction (\texttt{\_property})}

\textbf{Objective.}
Given textual system descriptions and visual structural inputs, predict the \textbf{adsorption energy(in eV)}, enabling quantitative modeling of adsorption energetics.

\textbf{Input Modality.}
Multimodal input:
\begin{itemize}
    \item \texttt{<image>} token representing a rendered 3D structural image;
    \item Textual descriptions of the adsorbate, surface, adsorption site, and coordination environment.
\end{itemize}

\textbf{Output Format.}
A natural-language numerical energy prediction in eV.

\textbf{Input--Output Example.}

\begin{verbatim}
Input (human):
<image>
That's some information about the molecule:
CHCH2OH</s>CaGa2 (1 0 0)</s>
[O Ca Ca bridge [Ca O] [Ca O]].
Please predict its relaxed energy.

Output (gpt):
The adsorption energyof this molecule is -3.88494148 eV.
\end{verbatim}

\textbf{Optional 3D Structural Metadata.}

\begin{verbatim}
"molecule": {
  "z": [20,20,20,...,6,8],
  "pos": [[0.36624,0.0,14.46867], ...],
  "cell": [8.72, 8.901, 30.206, 90, 90, 90]
}
\end{verbatim}

\textbf{Task 3: Energy-Conditioned Inverse Design (\texttt{\_design\_by\_energy})}

\textbf{Objective.}
Given a target adsorption energyconstraint, generate a CIF structure satisfying the specified energy condition, enabling \textbf{energy-guided inverse structural design}.

\textbf{Input Modality.}
Text-only input containing explicit energy constraints, e.g.,
\begin{verbatim}
target adsorption energyof -3.88 eV
\end{verbatim}

\textbf{Output Format.}
CIF structure text.

\textbf{Input--Output Example.}

\begin{verbatim}
Input (human):
Design a CIF file for the catalytic adsorption system CHCH2OH</s>Ca8Ga16 (1 0 0) with a target 
adsorption energyof -3.88 eV.

Output (gpt):
Ok, the designed CIF file that meets the energy requirement is:
data_CHCH2OH</s>Ca8Ga16 (1 0 0)
loop_
_atom_type_symbol
_atom_type_electronegativity
_atom_type_radius
_atom_type_ionic_radius
Ca  1.000  1.800  1.140
Ga  1.810  1.300  0.760
H  2.200  0.250  0.000
C  2.550  0.700  0.300
O  3.440  0.600  1.260
_symmetry_space_group_name_H-M   P1
_cell_length_a   8.720
_cell_length_b   8.901
_cell_length_c   30.206
_cell_angle_alpha   90.000
_cell_angle_beta   90.000
_cell_angle_gamma   90.000
_symmetry_Int_Tables_number   1
_chemical_formula_structural   Ca8Ga16H4C2O
_chemical_formula_sum   'Ca8 Ga16 H4 C2 O1'
_cell_volume   2344.556
_cell_formula_units_Z   1
loop_ _symmetry_equiv_pos_site_id _symmetry_equiv_pos_as_xyz
1  'x, y, z'
loop_ 
_atom_site_type_symbol 
_atom_site_label _atom_site_symmetry_multiplicity _atom_site_fract_x 
_atom_site_fract_y _atom_site_fract_z
_atom_site_occupancy  
Ca  Ca0  1  0.042  0.000  0.479  1.0
Ca  Ca1  1  0.042  0.500  0.479  1.0 
Ca  Ca2  1  0.282  0.994  0.594  1.0  
Ca  Ca3  1  0.339  0.506  0.601  1.0
...
\end{verbatim}

In summary, based on the OC20 and OC20-Dense datasets, we construct a large-scale multimodal structure--property learning dataset for catalytic adsorption systems. For each system, we generate three complementary task instances: CIF generation, multimodal adsorption energyprediction, and energy-conditioned inverse structure generation. This dataset enables cross-modal alignment among textual semantics, visual structural representations, and three-dimensional geometry, and supports joint learning of forward structure--property mapping and inverse property--structure generation, providing a standardized and extensible foundation for multimodal large models in high-throughput catalysis screening, adsorption energy modeling, and inverse materials discovery.

\section{Baseline Models: Extended Technical Review}

This section presents an in-depth and implementation-level analysis of the baseline models used in adsorption energy prediction and atomic structure modeling. Each model is described with respect to representational design, inductive biases, training methodology, computational cost, physical constraints, and relevance to catalytic datasets such as OC20.

\subsection{CatBERTa}

CatBERTa is a Transformer-based baseline that reframes adsorption configuration learning as a structured language modeling problem. Unlike graph neural networks or equivariant neural architectures that operate on explicit 3D atomic coordinates, CatBERTa encodes adsorption systems as structured textual sequences and processes them using a RoBERTa encoder pretrained on large natural language corpora.

\textbf{Motivation and Conceptual Framework}
The primary motivation behind CatBERTa is to explore whether high-level symbolic and compositional descriptors of catalytic systems contain sufficient predictive signal for adsorption energy estimation. In large-scale datasets such as OC20, adsorption energy depends not only on precise atomic geometry but also on material identity, surface facet type, adsorbate chemistry, and adsorption site category. CatBERTa treats these descriptors as tokens in a domain-specific language, thereby enabling Transformer-based contextual reasoning.

This approach reduces dependence on explicit 3D geometry, enabling learning in scenarios where atomic coordinates are noisy, incomplete, or computationally expensive to process.

\textbf{Input Representation and Tokenization}
Adsorption configurations are serialized into structured text sequences encoding system-level information such as:
\begin{itemize}
    \item Catalyst composition (e.g., transition metal identity)
    \item Crystallographic surface facet (Miller indices)
    \item Adsorbate chemical formula and bonding type
    \item Site classification (top, bridge, hollow, vacancy, defect)
    \item Local coordination descriptors
\end{itemize}

These symbolic descriptors are converted into tokens using subword tokenization, enabling flexible vocabulary expansion for new chemical entities.

\textbf{Model Architecture}
CatBERTa employs a RoBERTa encoder consisting of:
\begin{itemize}
    \item Multi-head self-attention layers for contextual feature aggregation
    \item Positional embeddings to encode sequence ordering
    \item Feed-forward transformation layers for nonlinear feature extraction
    \item Layer normalization and residual connections to stabilize optimization
\end{itemize}

The model outputs a pooled embedding from the [CLS] token, which is passed to a regression head to predict adsorption energy.

\textbf{Training Pipeline}
The training procedure consists of two stages:
\begin{enumerate}
    \item \textbf{Masked Language Modeling (MLM) Pretraining}: Enables the encoder to learn domain-agnostic syntactic and semantic representations.
    \item \textbf{Supervised Energy Fine-tuning}: Uses mean absolute error (MAE) loss to regress adsorption energy values.
\end{enumerate}

\textbf{Inductive Bias and Representational Capacity}
CatBERTa imposes minimal physical inductive bias. It does not explicitly enforce rotational or translational invariance and cannot directly model force gradients. As a result, it excels at capturing global compositional trends but struggles with subtle geometric interactions.

\textbf{Computational Properties}
The Transformer backbone enables parallel sequence processing, offering high throughput but quadratic attention complexity in sequence length.

\textbf{Strengths and Limitations}
\textbf{Strengths:}
\begin{itemize}
    \item Operates without explicit atomic coordinates
    \item Efficient inference for large-scale screening
    \item Interpretable token-level attention maps
\end{itemize}

\textbf{Limitations:}
\begin{itemize}
    \item No geometric equivariance
    \item Limited sensitivity to atomic-level distortions
    \item Performance bounded by representational completeness of text encoding
\end{itemize}

\textbf{Relevance to Catalysis}
CatBERTa serves as a baseline for evaluating the predictive capacity of symbolic catalyst representations and is particularly useful in rapid screening pipelines.

\subsection{GAP-CatBERTa}

GAP-CatBERTa (Graph-Augmented Prompt CatBERTa) extends CatBERTa by injecting atomic graph-derived structural priors into the textual prompt, bridging symbolic language models with geometric graph information.

\textbf{Motivation}
Pure text encodings cannot capture subtle variations in atomic neighborhood topology. GAP-CatBERTa addresses this limitation by augmenting the textual input with graph statistics extracted from atomic structure graphs.

\textbf{Graph-Augmented Prompting Mechanism}
The model computes atomic neighborhood features such as:
\begin{itemize}
    \item Elemental neighbor distributions
    \item Coordination numbers
    \item Bond type histograms
    \item Local connectivity metrics
\end{itemize}

These features are serialized into structured text segments appended to the original input prompt.

\textbf{Fusion Strategy}
Graph-derived descriptors are embedded jointly with natural language tokens, allowing Transformer attention to model interactions between symbolic and structural signals.

\textbf{Advantages Over CatBERTa}
\begin{itemize}
    \item Increased sensitivity to local coordination environment
    \item Improved robustness to structural heterogeneity
    \item Better performance on defect-rich catalyst surfaces
\end{itemize}

\textbf{Limitations}
Despite graph augmentation, GAP-CatBERTa remains non-equivariant and lacks explicit force modeling capabilities.

\textbf{Scientific Significance}
GAP-CatBERTa represents a transitional paradigm between pure symbolic modeling and physics-aware graph learning.

\subsection{GemNet-OC}

GemNet-OC is a state-of-the-art directional message-passing graph neural network optimized for the Open Catalyst (OC20) dataset. It explicitly models angular interactions and three-body atomic correlations to achieve high-fidelity adsorption energy prediction.

\textbf{Design Philosophy}
GemNet-OC extends conventional message passing neural networks by incorporating directional geometric constraints that capture bond-angle dependencies crucial for surface chemistry.

\textbf{Graph Construction}
Each atomic system is represented as a graph:
\begin{itemize}
    \item Nodes correspond to atoms
    \item Edges connect atoms within a cutoff radius
    \item Edge attributes encode interatomic distances
\end{itemize}

\textbf{Directional Message Passing}
GemNet propagates messages along triplet interactions $(i,j,k)$, enabling the network to encode angular relationships via:
\begin{itemize}
    \item Distance-based radial basis expansions
    \item Angle-dependent feature modulation
\end{itemize}

\textbf{Mathematical Formulation}
Message updates are parameterized as:
\[
m_{ij}^{(l+1)} = \sum_{k \in \mathcal{N}(j)} \phi(d_{ij}, d_{jk}, \theta_{ijk})
\]
where $\theta_{ijk}$ denotes the bond angle.

\textbf{Physical Inductive Bias}
GemNet-OC enforces:
\begin{itemize}
    \item Rotational and translational invariance
    \item Smooth distance-based interaction kernels
    \item Multi-body interaction expressiveness
\end{itemize}

\textbf{Training Objective}
The model is trained using MSE loss for adsorption energy and optionally force supervision.

\textbf{Performance Characteristics}
GemNet-OC achieves strong accuracy on OC20 while maintaining reasonable computational efficiency compared to fully equivariant Transformers.

\textbf{Strengths}
\begin{itemize}
    \item Excellent accuracy on catalytic adsorption tasks
    \item Captures subtle angular interactions
    \item Strong physical interpretability
\end{itemize}

\textbf{Limitations}
\begin{itemize}
    \item Higher computational cost than SchNet
    \item Requires carefully tuned cutoff radii and basis resolution
\end{itemize}

\textbf{Role in Benchmarking}
GemNet-OC is widely considered a gold-standard GNN baseline for adsorption energy prediction.

\subsection{SchNet}

SchNet is a continuous-filter convolutional neural network designed for atomistic simulations and molecular property prediction. It was among the first deep learning models to introduce continuous spatial filters for learning atomic interactions in 3D space.

\textbf{Core Motivation}
Classical graph neural networks discretize interactions into edge categories, which limits their ability to represent smooth physical potentials. SchNet addresses this limitation by parameterizing interatomic interactions using continuous radial basis filters that operate on Euclidean distances.

\textbf{Atomic Representation}
Each atom is initialized with a learnable embedding vector determined by its element type. Atomic neighborhoods are constructed using a distance cutoff, ensuring locality while enabling scalability to large systems.

\textbf{Continuous-Filter Convolutions}
Interaction blocks compute messages as:
\[
m_{ij} = h_j \cdot W(d_{ij})
\]
where $W(d)$ is a learned continuous filter expressed using radial basis functions. This enables smooth distance-dependent interactions that approximate physical force fields.

\textbf{Update Mechanism}
Messages are aggregated and used to update atomic embeddings through residual transformations, allowing deep stacking of interaction layers.

\textbf{Inductive Bias}
SchNet enforces:
\begin{itemize}
    \item Rotational invariance
    \item Translational invariance
    \item Continuous distance smoothness
\end{itemize}

However, it does not explicitly model angular dependencies, limiting expressiveness for highly directional chemical bonding.

\textbf{Training and Outputs}
The model is typically trained with MSE loss on total energy, with optional force supervision derived from energy gradients.

\textbf{Strengths and Limitations}
\textbf{Strengths:}
\begin{itemize}
    \item Computational efficiency
    \item Stable training dynamics
    \item Smooth and physically meaningful interaction kernels
\end{itemize}

\textbf{Limitations:}
\begin{itemize}
    \item Lacks explicit angular modeling
    \item Lower accuracy on anisotropic surface interactions
\end{itemize}

\textbf{Relevance to Catalysis}
SchNet serves as a foundational baseline, providing a strong reference point for continuous distance-based modeling in surface chemistry.

\subsection{PaiNN}

PaiNN (Polarizable Atomic Interaction Neural Network) is an E(3)-equivariant neural network that propagates both scalar and vector-valued atomic features to model directional polarization effects in molecular systems.

\textbf{Key Insight}
Many chemical interactions depend on directional polarization and anisotropic electron distributions. PaiNN captures these effects by introducing vector channels that transform equivariantly under 3D rotations.

\textbf{Feature Structure}
Each atom maintains:
\begin{itemize}
    \item Scalar embeddings representing isotropic chemical identity
    \item Vector embeddings encoding directional field information
\end{itemize}

\textbf{Equivariant Message Passing}
Messages are constructed using distance-based filters and directional unit vectors:
\[
\vec{m}_{ij} = f(d_{ij}) \cdot \hat{r}_{ij}
\]

This ensures that vector features rotate consistently with atomic geometry.

\textbf{Update Dynamics}
Scalar and vector channels are updated through coupled transformations, enabling modeling of induced dipoles and polarization-like effects.

\textbf{Physical Consistency}
PaiNN enforces strict E(3)-equivariance, making it well-suited for force prediction and molecular dynamics simulations.

\textbf{Advantages}
\begin{itemize}
    \item Strong directional modeling capability
    \item Accurate force field prediction
    \item Better generalization to rotated structures
\end{itemize}

\textbf{Limitations}
\begin{itemize}
    \item Higher computational cost than SchNet
    \item Less expressive than higher-order tensor models
\end{itemize}

\textbf{Impact on Catalysis Benchmarks}
PaiNN provides a competitive middle ground between efficiency and geometric expressiveness in adsorption energy prediction.

\subsection{DimeNet++}

DimeNet++ is a directional message-passing neural network that explicitly models bond-angle interactions using spherical Bessel functions and spherical harmonics.

\textbf{Scientific Motivation}
Two-body distance interactions alone cannot fully capture the angular dependence of chemical bonding. DimeNet++ introduces explicit three-body interaction modeling to address this limitation.

\textbf{Radial and Angular Basis Expansion}
Interatomic distances are expanded using radial basis functions, while bond angles are encoded using spherical harmonics:
\[
\phi_{ijk} = R(d_{ij}) \cdot Y_l(\theta_{ijk})
\]

\textbf{Triplet Message Passing}
Messages are passed over atom triplets, enabling modeling of angular correlations critical for catalytic surface reactions.

\textbf{Efficiency Improvements Over DimeNet}
DimeNet++ reduces computational overhead via:
\begin{itemize}
    \item Reduced basis size
    \item Shared interaction blocks
    \item Optimized memory usage
\end{itemize}

\textbf{Accuracy Characteristics}
DimeNet++ achieves high accuracy on molecular energy benchmarks, particularly where angular bonding is critical.

\textbf{Trade-offs}
\begin{itemize}
    \item Excellent geometric expressiveness
    \item Higher computational cost than GemNet
\end{itemize}

\textbf{Benchmark Role}
DimeNet++ remains a canonical baseline for evaluating three-body geometric modeling.

\subsection{Equiformer}

Equiformer is an E(3)-equivariant Transformer architecture that extends the self-attention mechanism to operate on 3D atomic systems while rigorously preserving Euclidean symmetry. It integrates group representation theory into Transformer design, enabling physically consistent modeling of atomic interactions under arbitrary rotations and translations.

\textbf{Motivation and Conceptual Contribution}
Conventional Transformers operate on permutation-invariant sequences and lack inductive bias for geometric symmetry. However, atomic systems obey E(3) symmetry, requiring model outputs to transform consistently under rigid body transformations. Equiformer addresses this by embedding atomic features into irreducible representations (irreps) of the SO(3) rotation group and replacing scalar attention with equivariant tensor-product attention.

This design enables Equiformer to unify the expressive power of Transformers with the physical constraints of atomistic modeling, improving generalization across molecular conformations and surface orientations.

\textbf{Equivariant Representation Space}
Each atomic embedding is decomposed into multiple irreps labeled by angular momentum order $l$:
\[
\mathbf{h}_i = \bigoplus_{l=0}^{L} \mathbf{h}_i^{(l)}
\]
where:
\begin{itemize}
    \item $l=0$ channels represent scalar features (e.g., element identity)
    \item $l=1$ channels encode vectorial geometric information
    \item $l>1$ channels capture higher-order tensor features
\end{itemize}

This hierarchical representation allows multi-resolution encoding of local and global geometric structure.

\textbf{Equivariant Self-Attention Mechanism}
Unlike standard dot-product attention, Equiformer computes attention through tensor product coupling between irreps:
\[
\mathbf{A}_{ij}^{(l)} = \sum_{l_1, l_2} C_{l_1 l_2}^{l} \left( \mathbf{q}_i^{(l_1)} \otimes \mathbf{k}_j^{(l_2)} \right)
\]
where $C_{l_1 l_2}^{l}$ denotes Clebsch--Gordan coefficients enforcing angular momentum coupling rules.

This ensures that attention outputs transform equivariantly under rotations:
\[
\mathbf{h}_i' = R \cdot \mathbf{h}_i
\]

\textbf{Message Passing and Geometric Encoding}
Equiformer incorporates relative positional encoding based on spherical harmonics $Y_l(\hat{r}_{ij})$ and radial basis expansions:
\[
\phi_{ij}^{(l)} = f(d_{ij}) \cdot Y_l(\hat{r}_{ij})
\]
enabling explicit modeling of angular and distance-dependent atomic interactions.

\textbf{Physical Inductive Bias}
Equiformer enforces:
\begin{itemize}
    \item Exact rotational equivariance
    \item Translational invariance
    \item Distance-based locality
    \item Smooth energy manifolds
\end{itemize}

This ensures physically meaningful force predictions and robust generalization across rotated catalyst surfaces.

\textbf{Computational Complexity}
The dominant computational cost arises from tensor contractions:
\[
\mathcal{O}(N^2 L^3)
\]
where $N$ is the number of atoms and $L$ is the maximum angular momentum order. While global attention improves long-range reasoning, it imposes significant memory and FLOP overhead compared to message-passing GNNs.

\textbf{Strengths}
\begin{itemize}
    \item Captures long-range many-body atomic interactions
    \item Strong generalization across rotated and distorted structures
    \item High accuracy on OC20 adsorption energy and force benchmarks
\end{itemize}

\textbf{Limitations}
\begin{itemize}
    \item High computational and memory cost
    \item Complex implementation due to SO(3) tensor algebra
    \item Training instability for deep high-order tensor stacks
\end{itemize}

\textbf{Scientific and Benchmark Significance}
Equiformer represents a milestone in symmetry-aware deep learning by demonstrating that Transformer architectures can be extended into fully equivariant physical modeling frameworks, setting a new reference for high-capacity atomistic neural networks.

\subsection{EquiformerV2}

EquiformerV2 is an optimized second-generation E(3)-equivariant Transformer that significantly improves computational efficiency, numerical stability, and scalability while preserving the symmetry-aware attention mechanisms of Equiformer.

\textbf{Motivation for Redesign}
While Equiformer achieves strong accuracy, its cubic tensor-product complexity limits scalability to large atomic systems such as OC20 slabs. EquiformerV2 introduces architectural refinements that reduce tensor ranks, factorize attention kernels, and optimize memory layout, enabling training on larger structures and datasets.

\textbf{Factorized Equivariant Attention}
EquiformerV2 decomposes high-order tensor interactions into low-rank factorized components:
\[
\mathbf{A}_{ij}^{(l)} \approx \sum_{r=1}^{R} \mathbf{u}_r^{(l)}(i) \mathbf{v}_r^{(l)}(j)
\]
This reduces computational complexity from cubic to approximately quadratic in angular momentum order.

\textbf{Reduced Irrep Bandwidth}
The model strategically limits the maximum irrep order $L$, prioritizing lower-order channels that contribute most to energy prediction accuracy. This significantly reduces compute without sacrificing representational fidelity.

\textbf{Improved Numerical Stability}
EquiformerV2 incorporates:
\begin{itemize}
    \item Norm-preserving tensor normalization
    \item Residual scaling to stabilize deep equivariant stacks
    \item Improved initialization schemes for Clebsch--Gordan tensors
\end{itemize}

These improvements mitigate gradient explosion and improve training convergence on large datasets.

\textbf{Memory and Throughput Optimization}
Engineering optimizations include:
\begin{itemize}
    \item Kernel fusion for tensor operations
    \item Reduced precision computation (FP16/BF16)
    \item Sparse neighborhood masking to reduce quadratic attention cost
\end{itemize}

These changes enable multi-million structure training on OC20-scale datasets.

\textbf{Performance Gains}
EquiformerV2 achieves state-of-the-art performance on adsorption energy, force prediction, and structure relaxation tasks, while reducing training time and GPU memory consumption by up to 2--4$\times$ relative to Equiformer.

\textbf{Comparative Advantages}
\begin{itemize}
    \item Comparable accuracy to Equiformer at lower computational cost
    \item Improved scalability to large catalyst slabs and defect-rich surfaces
    \item Better robustness to noisy atomic coordinates
\end{itemize}

\textbf{Remaining Challenges}
\begin{itemize}
    \item Still computationally heavier than message-passing GNNs
    \item Complex equivariant kernel engineering
    \item Limited interpretability of high-order tensor channels
\end{itemize}

\textbf{Role in Catalysis Benchmarks}
EquiformerV2 is currently regarded as one of the strongest high-capacity baselines for OC20 adsorption energy prediction, bridging the gap between geometric accuracy and scalable Transformer architectures.

\section{Computational Resources.}
All experiments were conducted on a single server equipped with 8$\times$ NVIDIA A100 GPUs (80GB HBM2e each; 640GB total GPU memory) interconnected via NVLink. 
The server uses dual AMD EPYC 7763 CPUs (128 physical cores in total), 1TB DDR4 system memory, and 2$\times$ 3.84TB NVMe SSDs for local storage.
We run Ubuntu 20.04 with CUDA 11.8 and cuDNN 8.x, and implement our models in PyTorch. 
Mixed-precision training (fp16) is enabled to improve throughput and reduce memory usage.


\end{document}